\documentclass[letterpaper,journal]{IEEEtran}
\usepackage{amsmath,amsfonts}
\usepackage{textcomp}
\usepackage{stfloats}
\usepackage{url}
\usepackage{graphicx}
\usepackage{cite}
\usepackage{multirow}
\usepackage{array,booktabs,tabularx}
\usepackage[shrink=30]{microtype}
\usepackage[hidelinks]{hyperref}
\hypersetup{
    pdftitle={ActMVS++: Online Monocular Active Reconstruction with Accurate Pose Estimation and Hierarchical Planning},
    pdfauthor={Yixuan Han, Guo Pu, Zhouhui Lian}
}

\newenvironment{notetopractitioners}
  {\renewcommand{\abstractname}{Note to Practitioners}%
   \begin{abstract}}
  {\end{abstract}}

\begin{document}

\title{ActMVS++: Online Monocular Active Reconstruction with Accurate Pose Estimation and Hierarchical Planning}

\author{Yixuan~Han$^{\dagger}$ \qquad Guo~Pu$^{\dagger}$ \qquad Zhouhui~Lian$^{*}$\\[3pt]
    {\normalsize Wangxuan Institute of Computer Technology, Peking University}\\[1pt]
    {\small $^{\dagger}$Equal contribution. \qquad $^{*}$Corresponding author.}}

\maketitle

\begin{abstract}
Active scene reconstruction enables robots, including unmanned aerial vehicles (UAVs), to autonomously acquire observations while jointly planning motion and constructing 3D models of unknown environments. However, many existing systems are evaluated with ground-truth poses and depth measurements, whereas practical deployment must cope with odometry drift, sensor noise, and constrained sensing payloads. This paper presents ActMVS++, an online monocular active reconstruction system for UAVs. The system maintains separate navigation and reconstruction pose streams: onboard odometry supports metric flight control and waypoint execution, while reconstruction poses are initialized from two-view geometry and refined against a Gaussian map. A hierarchical planner coordinates global scene traversal and local next-best-view search, while a view factor graph selects covisible references for multi-view stereo depth estimation and incremental map updates. At both tested levels of simulated odometry drift on Replica,
ActMVS++ outperforms the three evaluated active reconstruction
baselines. AirSim evaluations validate the pose-estimation and planning design under realistic odometry. Real-world UAV experiments further demonstrate the feasibility of the complete online closed-loop system for indoor monocular reconstruction.
\end{abstract}

\begin{notetopractitioners}
    This work addresses autonomous indoor 3D reconstruction for UAV
applications such as industrial inspection, facility digitization,
and post-disaster assessment. Existing active reconstruction
systems often depend on depth sensors, motion-capture
infrastructure, or ground-truth poses, which limits deployment on
lightweight platforms. ActMVS++ instead uses monocular cameras and
onboard visual-inertial odometry for flight control, while
estimating a separate reconstruction pose through two-view
geometry and render-based refinement. A hierarchical planner
coordinates global traversal and local next-best-view selection,
and multi-view stereo provides depth for incremental mapping. The
system has been evaluated in Replica, AirSim, and real indoor UAV
experiments. Current
implementation is server-assisted and requires reliable wireless
communication and substantial GPU resources; improving onboard
efficiency and robustness in large-scale or visually degraded
environments remains future work.
\end{notetopractitioners}


\section{Introduction}
\IEEEPARstart{A}{ctive} scene reconstruction is a critical capability for robots including Unmanned Aerial Vehicles (UAVs) to achieve autonomous navigation and reconstruction in unknown environments~\cite{chen2011active}.
This ability is indispensable for applications ranging from industrial inspection to disaster response, where manual data acquisition can be costly.
While passive reconstruction methods such as SfM~\cite{schonberger2016structure} and SLAM~\cite{mur2015orb} process manually-collected data, active reconstruction methods dynamically plan sensor trajectories to realize online scene reconstruction with maximized scene coverage. This requires online construction of a spatial representation that supports both collision-free navigation and reconstruction-aware view planning~\cite{isler2016information,bircher2016receding}.

UAV deployment also requires a reliable source of camera poses.
Many active reconstruction systems are evaluated using ground-truth
camera poses in simulation~\cite{chen2025activegamer,jin2024gs,
li2025active3d,feng2024naruto,li2025activesplat}.
Some indoor UAV experiments use external motion capture for
localization~\cite{huang2018active,almadhoun2019guided}.
In ActiveGS~\cite{jin2025activegs}, for example, OptiTrack provides
the UAV poses used for map updates. Such systems require a costly
array of cameras installed and calibrated around the flight area,
and tracking is limited to the instrumented volume.
A common, lightweight alternative for UAV localization is onboard
visual-inertial odometry (VIO)~\cite{qin2018vins,qin2019vins-fusion},
which can estimate metric poses using only a camera and an IMU.
Although these estimates can suffice for waypoint tracking,
accumulated drift can cause observations of the same surface to
be mapped to different locations, degrading reconstruction quality.
Fig.~\ref{fig:replica} illustrates this effect on Replica. Replacing
ground-truth poses with simulated odometry at the nominal drift level
reduces mean novel-view PSNR by more than 10\,dB for each of the
three baselines (Table~\ref{tab:replica_noise_avg}).

\begin{figure*}[ht]
    \centering
    \includegraphics[width=0.85\textwidth]{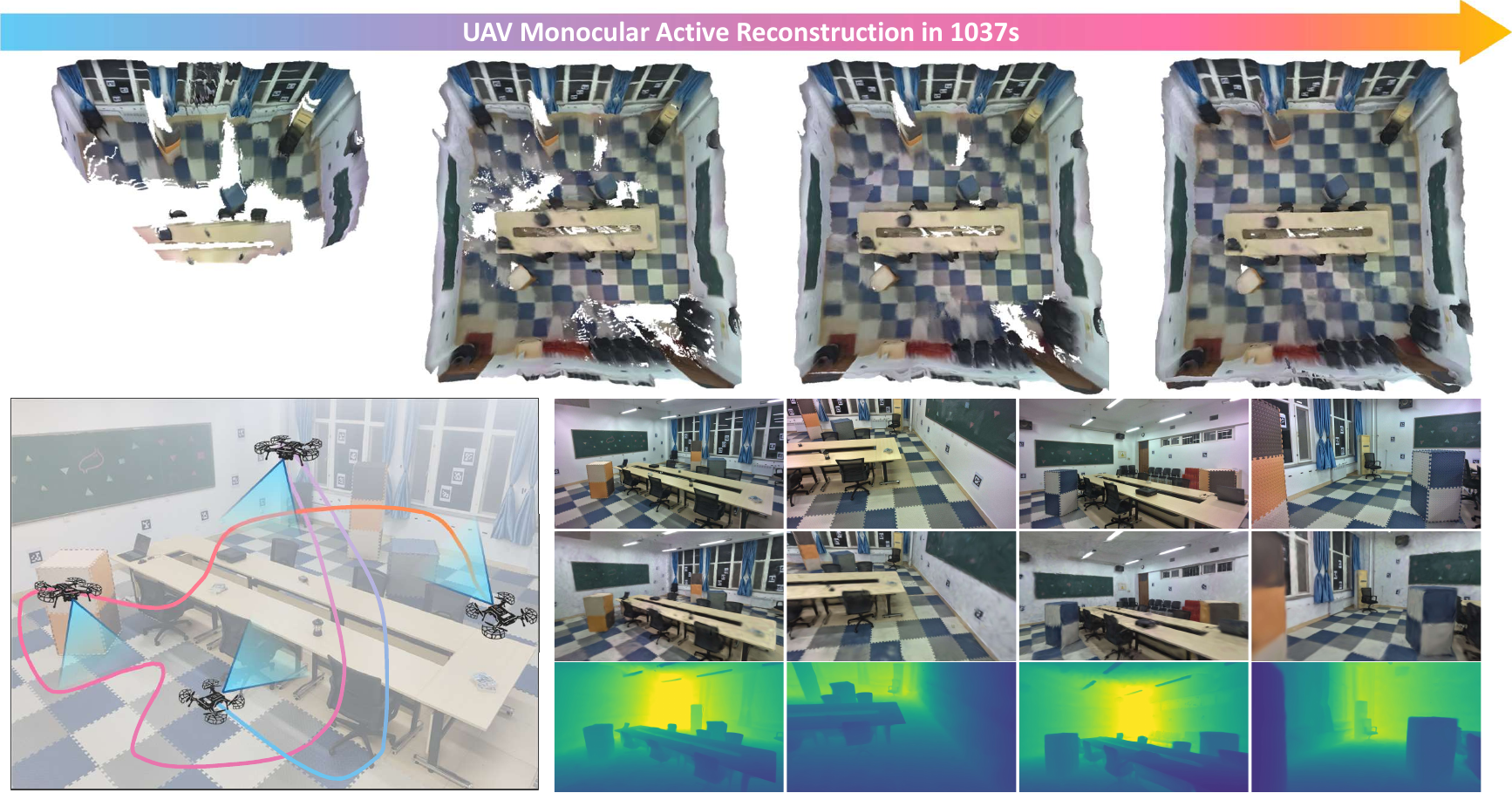}
    \caption{ActMVS++ monocular active reconstruction process showing intermediate mesh, UAV trajectory, and rendered image
with depth maps.}
    \label{fig:teaser}
    \vspace{-10pt}
\end{figure*}

ActMVS~\cite{pu2026actmvs} proposes a preliminary monocular framework for active reconstruction. ActMVS models covisibility among keyframes using a voxel map to enable high-quality depth estimation via Multi-view Stereo (MVS). While ActMVS has been validated in the AirSim simulator, monocular active reconstruction for UAVs still faces two major challenges before real-world deployment.

First, ActMVS was evaluated with simulator-provided camera poses,
an assumption also made in several active reconstruction studies
~\cite{chen2025activegamer,jin2024gs,li2025active3d,
feng2024naruto,li2025activesplat}. On a physical UAV, onboard
visual-inertial odometry (VIO)~\cite{qin2018vins,qin2019vins-fusion}
provides metric state estimates for waypoint tracking. An estimate
that is adequate for tracking a nearby waypoint can still introduce
relative pose errors between keyframes. MVS uses these relative poses
to project depth hypotheses into reference images, so a pose error
can corrupt the depth estimate before it is fused into the map.
This motivates estimating camera poses specifically for reconstruction
while retaining onboard odometry for flight control.

Second, the quality of MVS depth also depends on the trajectory along
which the images are acquired. ActMVS selects the next-best view (NBV)
from nearby candidates, which provides little guidance toward distant
unexplored regions. It then interpolates intermediate views along the
path to the selected NBV. When a short translation is accompanied by
a large change in viewing direction, denser interpolation alone cannot
provide a wider baseline. Monocular active reconstruction therefore
requires both a strategy for visiting unexplored regions and a way to
maintain suitable baselines and view overlap along the route.

To address these challenges, we propose ActMVS++ (Fig.~\ref{fig:teaser}), an online monocular active reconstruction system for UAVs. This framework builds upon ActMVS and introduces two key optimizations for real-world deployment.
First, VIO still provides odometry pose for execution of our planned path. To prevent pose drifting from degrading multi-view geometry consistency, we introduce a pose module that estimates reconstruction poses. It leverages two-view geometry priors to obtain initial poses for new keyframes and refine through render-based optimization. During system initialization, the reconstruction trajectory is aligned with the odometry trajectory through a similarity transformation, thereby inheriting the metric scale and navigation coordinate frame required for physical UAV operation.
Second, to enhance exploration efficiency and reconstruction completeness, we propose a hierarchical path planning strategy. We uniformly distribute anchors to partition the scene into distinct local search regions, and restrict the NBV sampling space to these local regions. This enables timely assessment of reconstruction status in the current sub-region and transition to the next, ensuring complete scene coverage.
We evaluate ActMVS++ on Replica~\cite{straub2019replica} with simulated
odometry drift in Habitat~\cite{savva2019habitat}. At both tested drift
levels, ActMVS++ achieves the best mean results among the four evaluated
methods on all five rendering and mesh quality metrics. To our knowledge,
this work provides an early demonstration of closed-loop monocular
MVS-based active reconstruction on a physical UAV using onboard
visual-inertial odometry for navigation without external motion capture.\looseness=-1

Building on the monocular MVS mapping framework of ActMVS~\cite{pu2026actmvs},
we make the following contributions:
\begin{itemize}
    \item We present ActMVS++, a framework for online
    monocular active reconstruction that integrates pose estimation,
    MVS mapping, and view planning in a closed loop. We demonstrate the
    framework on a UAV in two indoor environments without depth sensors
    or external motion capture.

    \item We introduce a dual-stream pose estimation scheme that uses
    onboard visual-inertial odometry for flight control and metric
    alignment. For reconstruction, we initialize keyframe poses from
    two-view geometry and refine them against the current Gaussian map
    before MVS depth estimation.

    \item We develop a hierarchical planner that combines global anchor
    traversal with local next-best-view selection. It inserts transfer
    views as needed to maintain suitable baselines and view overlap for MVS.
\end{itemize}

\begin{table}[t]
  \caption{Comparison of ActMVS and ActMVS++.}
  \label{tab:actmvs_extension}
  \centering
  \footnotesize
  \setlength{\tabcolsep}{3pt}
  \renewcommand{\arraystretch}{1.12}
  \begin{tabularx}{\columnwidth}{@{}
    >{\raggedright\arraybackslash}p{0.18\columnwidth}
    >{\raggedright\arraybackslash}p{0.29\columnwidth}
    >{\raggedright\arraybackslash}X@{}}
    \toprule
    Aspect & ActMVS & ActMVS++ \\
    \midrule
    Camera poses
      & Supplied GT poses used for mapping and planning
      & Odometry for navigation and metric alignment.
        Two-view initialization and render-based refinement for reconstruction. \\
    \midrule
    NBV selection
      & Local sampling scored by unknown voxels and travel distance
      & Global anchor tour with local NBV search guided by unknown voxels
        and rendered opacity \\
    \midrule
    View transitions
      & Interpolation along the A* path to the NBV
      & A transfer view is added when the path is too short for the required
        change in viewing direction \\
    \midrule
    MVS reference selection
      & View factor graph with voxel-frame visibility
      & Retained from ActMVS \\
    \midrule
    Depth for mapping
      & MVS depth refined by global depth optimization
      & MVS depth used directly for map updates \\
    \midrule
    Evaluation
      & Replica and AirSim
      & Replica, AirSim with VINS-Mono, and real-world UAV flights \\
    \bottomrule
  \end{tabularx}
  \par\smallskip
\end{table}

\section{Related Work}\label{sec2}
\subsection{Scene Reconstruction}
Classic 3D scene reconstruction methods~\cite{moulon2016openmvg} such as COLMAP~\cite{schonberger2016structure} utilize multi-view images to reconstruct scenes through complex pipelines involving keypoint detection~\cite{detone2018superpoint}, image matching~\cite{sarlin2020superglue}, camera localization~\cite{brachmann2017dsac}, triangulation~\cite{hartley1997triangulation}, and bundle adjustment~\cite{agarwal2010bundle}. These methods typically represent scenes as sparse point clouds. Classic visual SLAM methods~\cite{zhou2015structslam,mur2017orb,campos2021orb} like ORB-SLAM~\cite{mur2015orb} adopt similar pipelines with greater emphasis on real-time simultaneous localization and mapping.
Recent learning-based approaches have revolutionized scene reconstruction. NeRF~\cite{mildenhall2021nerf} and 3DGS~\cite{kerbl20233d} introduced differentiable scene representations. Feedforward methods~\cite{wang2024dust3r,cabon2025must3r,yang2025fast3r,duisterhof2024mast3r,wang2024vggsfm} such as VGGT~\cite{wang2025vggt} directly predict 3D scenes from images, significantly simplifying reconstruction pipelines. Single-image methods~\cite{pu2023sinmpi, liang2025wonderland, pu2024pano2room, huang2025midi} like CAST~\cite{yao2025cast} achieve scene reconstruction from only a single image, greatly enhancing accessibility. These passive reconstruction methods rely on manually captured data. \looseness=-1

\vspace{-3pt}

\subsection{Active Scene Reconstruction}
Active reconstruction jointly optimizes scene mapping and sensor
trajectories to improve reconstruction coverage and efficiency.
Traditional approaches plan collision-free paths over voxel maps or
meshes~\cite{bircher2016receding}. Recent neural reconstruction methods
use the estimated scene state to guide viewpoint selection. For example,
NARUTO~\cite{feng2024naruto} constructs an explicit uncertainty volume,
while 3DGS-based methods such as GS-Planner~\cite{jin2024gs},
HGS-Planner~\cite{xu2024hgs}, and ActiveGS~\cite{jin2025activegs}
combine Gaussian representations with volumetric maps for reconstruction
and spatial reasoning. Other methods employ Fisher information
~\cite{jiang2024fisherrf} or topology-aware representations such as
Voronoi graphs~\cite{li2025activesplat} to evaluate candidate
viewpoints. Most of these systems rely on RGB-D cameras or LiDARs to
directly obtain dense geometry for occupancy mapping.

Viewpoint planning strategies can be broadly categorized into local and
global approaches. ActiveGAMER~\cite{chen2025activegamer},
GS-Planner~\cite{jin2024gs}, ActiveGS~\cite{jin2025activegs}, and
NARUTO~\cite{feng2024naruto} mainly select next-best views from a local
candidate space according to unexplored regions, rendering quality, or
representation uncertainty. Although computationally efficient, local
selection may overlook distant unexplored regions. HGS-Planner
~\cite{xu2024hgs} partitions the scene into cuboid subspaces, while
ActiveSplat~\cite{li2025activesplat} uses a Voronoi graph and
hierarchical clustering to provide global traversal guidance. These
planning strategies are primarily designed for systems with direct depth
measurements. In monocular MVS-based reconstruction, however, viewpoint
selection and path interpolation must additionally preserve sufficient
baseline, bounded relative rotation, and image overlap for reliable
depth estimation.

Most active reconstruction methods are evaluated in simulation with
ground-truth poses and depth measurements
~\cite{feng2024naruto,jin2024gs,li2025activesplat,
jiang2024fisherrf,chen2025activegamer,li2025active3d}, and their
robustness to real odometry drift and platform disturbances remains less
explored. Recent systems have demonstrated active reconstruction on
Unmanned Ground Vehicles (UGVs)~\cite{xu2024hgs,tao2025rt}, where the
motion is typically constrained to a relatively stable ground platform.
UAV deployment introduces additional challenges due to six-degree-of-
freedom motion, hovering instability, and motion-induced image
degradation. ActiveGS~\cite{jin2025activegs} demonstrates UAV-based
active reconstruction using an external motion-capture system for
accurate localization. In contrast, ActMVS++ retains onboard visual-inertial odometry for metric navigation and waypoint execution, while
estimating and refining separate reconstruction poses to improve monocular MVS
and 3DGS reconstruction quality.

\vspace{-3pt}

\subsection{Depth Estimation}
Monocular depth networks~\cite{ranftl2021vision,yang2024depth} predict scale-ambiguous depth from single images but lack metric accuracy. Multi-View Stereo estimates geometrically consistent depth from posed multi-view images using epipolar geometry~\cite{wang2024learning}. Traditional MVS~\cite{seitz2006comparison} optimizes per-pixel depth hypotheses via photometric consistency, suffering from $O(n^2)$ view-pair complexity.
Learning-based MVS methods~\cite{yao2018mvsnet,wang2021patchmatchnet,sayed2022simplerecon,izquierdo2025mvsanywhere} enable dense depth prediction and enhance robustness through learnable cost volume aggregation. However, these MVS methods typically process only around 8 reference frames, lacking global context. ActMVS~\cite{pu2026actmvs} adapt the feedforward MVS method MVSA~\cite{izquierdo2025mvsanywhere} for initial dense depth prediction, and further enhance it with a global depth optimization to achieve improved global depth consistency.

\section{Method}\label{sec3}
\subsection{Overview}

\begin{figure*}[ht]
    \centering
    \includegraphics[width=0.85\textwidth]{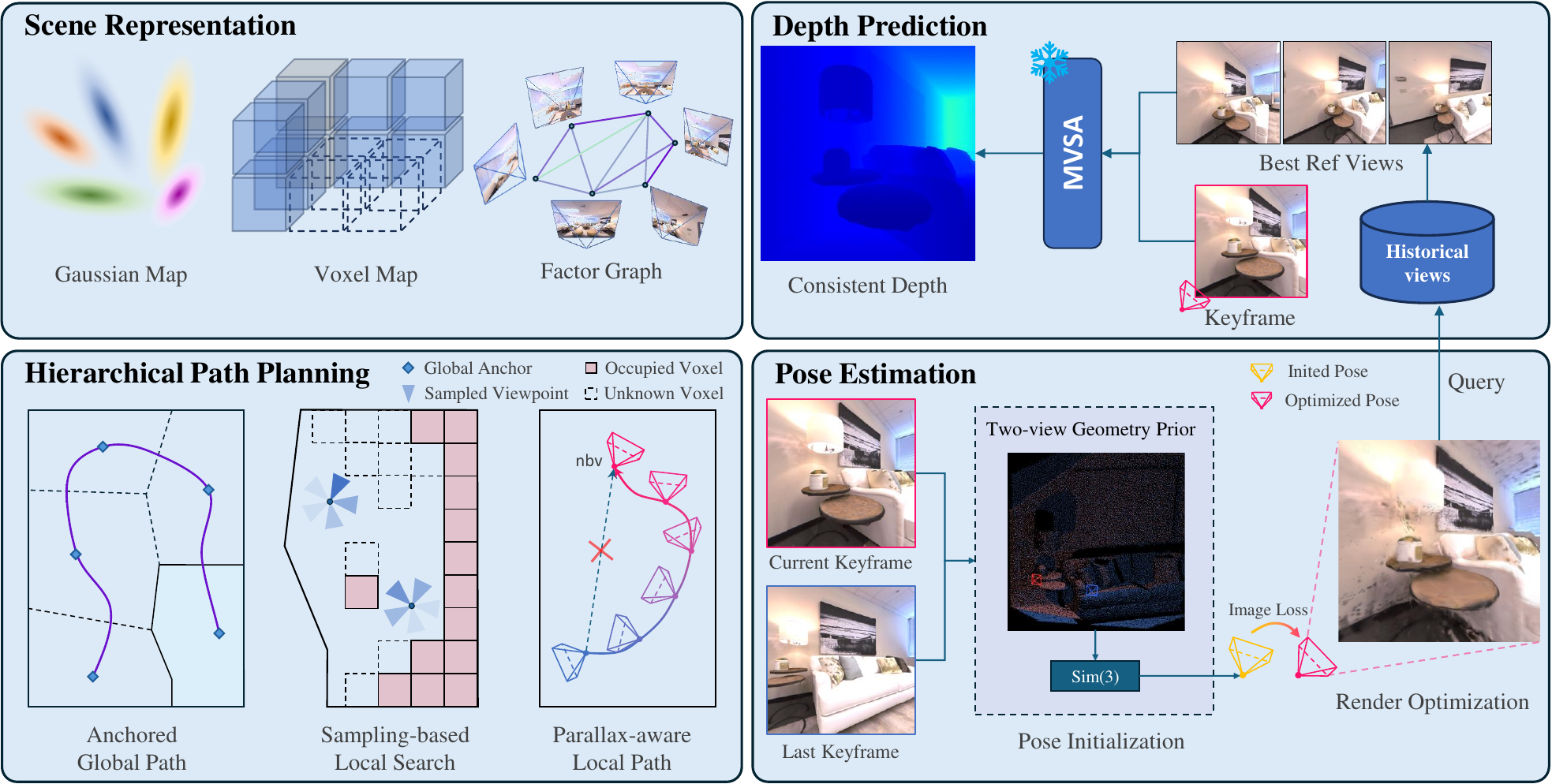}
    \caption{ActMVS++ actively reconstructs environments through iterative view planning and incremental mapping. At each timestep $t$, the system accepts RGB images $\mathbf{I}_t$ as input and predicts its camera pose. Then we query optimal MVS reference views for MVSA to predict a dense depth map $\mathbf{D}_t$, which is used for updating the View Factor Graph $\mathcal{G}_f$, Voxel Map $\mathcal{M}_v$, and Gaussian Splatting Map $\mathcal{M}_g$.}
    \label{fig:overview}
    \vspace{-10pt}
\end{figure*}

ActMVS++ builds a hybrid scene representation that combines a
voxel map for spatial reasoning, a Gaussian map for high-fidelity
surface reconstruction, and a view factor graph for modeling
voxel-frame visibility. In ActMVS~\cite{pu2026actmvs}, the view factor graph serves two purposes: selecting covisible reference views for MVS and refining the predicted depth maps across keyframes to improve their
consistency. During depth refinement, ActMVS reprojects depth estimates between
covisible keyframes connected in the view factor graph and iteratively
updates the depth maps to reduce discrepancies in overlapping regions. ActMVS++ retains graph-based reference selection and
uses the MVS depth predictions directly to update the voxel and
Gaussian maps. We omit global depth optimization to limit the
processing time between keyframe acquisition and the next planning
step.

The system further maintains two pose streams with distinct roles. At timestep $t$, the navigation pose $\mathbf{P}^{\mathrm{odom}}_t$ is provided by simulator measurements or onboard odometry and is used for metric alignment, waypoint tracking, and UAV control. In parallel, the reconstruction pose $\mathbf{P}_t$ is estimated by our pose estimation module for MVS depth prediction, map updates, and viewpoint planning. Both $\mathbf{P}_t^{\mathrm{odom}}$ and $\mathbf{P}_t$ map points
from their respective world frames to the camera frame at time $t$. During initialization, the two coordinate frames are aligned, allowing planned viewpoints to be transformed into the navigation frame for execution. The system incrementally updates a scene representation comprising the view factor graph $\mathcal{G}_f$, voxel map $\mathcal{M}_v$, and Gaussian map $\mathcal{M}_g$, as illustrated in Fig.~\ref{fig:overview}.

\subsection{Hybrid Scene Representations}

We employ a View Factor Graph $\mathcal{G}_f = (\mathcal{V}, \mathcal{E})$ to model inter-frame geometric relationships essential for MVS prediction. Nodes $\mathbf{v}_t \in \mathcal{V}$ store view images, MVS-predicted depth maps, camera poses and camera intrinsics $\{\mathbf{I}_t, \mathbf{D}_t, \mathbf{P}_t, \mathbf{K}_t\}$, while edges $\mathcal{E}$ encode voxel-frame visibility weights indicating geometric overlap. \looseness=-1

Following~\cite{isler2016information,bircher2016receding}, our Voxel Map $\mathcal{M}_v$ builds upon OctoMap~\cite{hornung2013octomap}. Each voxel stores an occupancy probability $p \in [0,1]$ and is updated incrementally using depth-derived point clouds. This representation serves as both an occupancy map for collision-free planning and a visibility model for co-visible surfaces.

We adopt Gaussian surfels~\cite{dai2024high} to construct the Gaussian Splatting Map $\mathcal{M}_g$ for high-fidelity surface modeling. This differentiable representation employs alpha-blending rendering to generate color $\mathbf{I_g}$, depth $\mathbf{D_g}$, normal $\mathbf{N_g}$, and opacity $\mathbf{O_g}$ maps.

\subsection{Online Active Reconstruction Process}

During initialization, we sample $k$ viewpoints with uniform baselines near the origin to bootstrap scene representations. Thereafter, the pipeline alternates between planning and mapping phases.

\subsubsection{Planning Phase}
At each planning step, we search for the next-best view within the current
sub-region. Candidate viewpoints are sampled and evaluated using a weighted
utility that combines the number of visible unknown voxels and the fraction
of low-opacity pixels in the rendered view. The highest-scoring collision-free
candidate is selected as the NBV. We then use A* search~\cite{hart1968formal}
on the voxel map $\mathcal{M}_v$ to plan a path to the selected viewpoint.

When the best utility in the current sub-region falls below a
threshold, the planner follows the global traversal order and
switches to the next sub-region. Exploration terminates after all
sub-regions have been sufficiently covered. A collision-free
trajectory is generated along the A* path, with intermediate
viewpoints inserted to maintain sufficient view overlap and
baseline for subsequent MVS prediction. The resulting trajectory
is then transformed into the navigation frame for UAV execution.

\subsubsection{Mapping Phase}
First, we model inter-frame covisibility by computing pairwise overlaps $\Omega_{tj}$ via voxel map. The graph $\mathcal{G}_f$ updates by inserting $\{\mathbf{I}_t, \mathbf{P}_t\}$ and connecting to the top-$k$ neighbors with edge weights $\Omega_{tj}$.

Subsequently, we adapt MVSA~\cite{izquierdo2025mvsanywhere} to estimate dense depth $\mathbf{D}_t$ with neighbors selected from $\mathcal{G}_f$ as reference views. To reduce per-keyframe computation, ActMVS++ uses $\mathbf{D}_t$ directly for map updates, omitting the iterative cross-view depth
refinement used in ActMVS~\cite{pu2026actmvs}.

Finally, we update $\mathcal{M}_v$ via probabilistic occupancy integration. For $\mathcal{M}_g$, we perform Gaussian primitive initialization via depth point cloud projection in low-opacity areas where rendered opacity satisfies $\mathbf{O_g} < 0.1$. $\mathcal{M}_g$ is optimized by minimizing photometric and depth $\mathcal{L}_1$ losses against all $\{\mathbf{I}_t, \mathbf{D}_t\}$ in $\mathcal{G}_f$.

\subsection{Voxel-Frame Visibility Modeling}

\begin{figure}[t]
    \centering
    \includegraphics[width=0.45\textwidth]{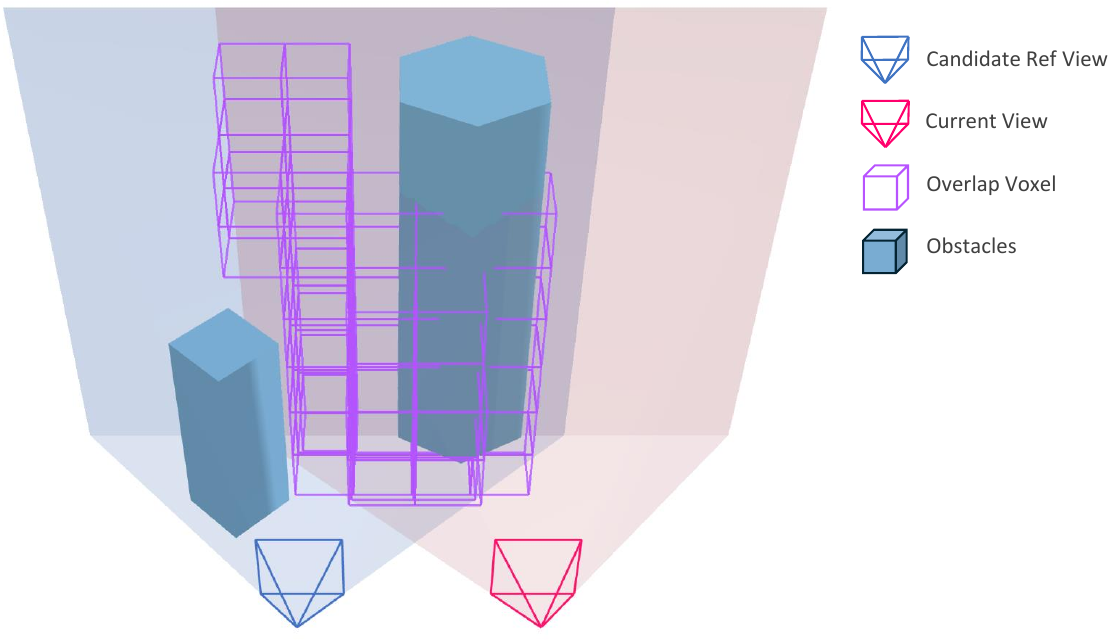}
    \caption{Visualization of voxels in the overlapped region of current view and candidate reference view. Voxels obstructed were excluded to prevent interference caused by area invisible to either of the two viewpoints.}
    \vspace{-15pt}
    \label{fig:frustum}
\end{figure}

Reliable MVSA depth prediction requires reference views with sufficient covisibility. Pose proximity based on position and view direction similarity cannot account for occlusions, while feature matching is computationally expensive and may be unreliable in repetitive-texture regions. We therefore exploit the voxel and Gaussian maps to efficiently estimate occlusion-aware frame visibility, as illustrated in Fig.~\ref{fig:frustum}.

To identify the voxels visible from view $t$, we first render a depth
map $\mathbf{D}_{g,t}$ from the Gaussian map $\mathcal{M}_g$ using
the camera pose $\mathbf{P}_t$ and intrinsics $\mathbf{K}_t$.
We then project each voxel center $\vartheta_k$ into view $t$,
obtaining its image coordinates $(u_k,v_k)$ and its depth $d_k$
along the camera's optical axis:
\begin{equation}
(u_k,v_k,d_k)
=
\pi_{\mathbf{P}_t,\mathbf{K}_t}(\vartheta_k),
\qquad
\vartheta_k \in \mathcal{M}_v.
\end{equation}
The visibility mask contains the indices of voxels whose projections
lie within the image and whose depths do not exceed the rendered
depth at the corresponding pixels:

\begin{multline}
M_{t} = \{k \mid d_{k} \in (0, \mathbf{D}_{g,t}[u_k,v_k]) \\
\wedge\; u_{k} \in [0, W) \wedge v_{k} \in [0, H) \},
\label{eq:mask}
\end{multline}
Here, $W$ and $H$ denote the image width and height, respectively.

This establishes the fundamental voxel-to-frame relationship that underpins our covisibility modeling and provides efficient overlap calculation by a single Logical AND operation.

\textit{Inter-Frame Relation Modeling}: To enhance the 3D consistency of depth predictions, we calculate covisibility between source and reference frames as:
\begin{equation}
    \Omega_{ij} = |M_i \cap M_j| = \sum_{k=1}^{|\mathcal{M}_v|} \mathbb{I}[M_i^k = 1 \land M_j^k = 1],
\end{equation}
where $\mathbb{I}$ is the indicator function.

For a world-to-camera pose $\mathbf{P}_i$ with rotation $\mathbf{R}_i$
and translation $\mathbf{t}_i$, the camera center in world coordinates
is $\mathbf{c}_i = -\mathbf{R}_i^\top \mathbf{t}_i$.
We combine the covisibility $\Omega_{ij}$ and the baseline
$\|\mathbf{c}_i-\mathbf{c}_j\|_2$ to compute the reference-view
score $\sigma_{ij}$.
\begin{equation}
\sigma_{ij} =
\left\{
\begin{aligned}
    \lambda_{1} \Omega_{ij} + \lambda_{2}\|\mathbf{c}_i - \mathbf{c}_j\|_2, & \quad \Omega_{ij} \geq \epsilon \\
    0, & \quad else
\end{aligned}
\right.
\end{equation}
where \(\epsilon\) is a threshold set to 50 voxels, which discards viewpoints with negligible frustum overlap.

Although MVSA performs camera metadata normalization to maintain scene scale-agnostic properties, our experiments reveal that selecting reference frames with excessively small baselines relative to the input frame can magnify discrepancies in depth predictions. Conversely, reference frames with excessively distant baselines introduce low feature similarity and degrade depth accuracy. To address this, we impose a spatial-angular constraint on camera translation $ \delta_{\min} \leq \|\mathbf{c}_i - \mathbf{c}_j\|_2 \leq \delta_{\max} $ and orientation $ \theta_{\min} \leq \arccos(\mathbf{n}_i \cdot \mathbf{n}_j) \leq \theta_{\max} $,
where $\mathbf{n}$ denotes the optical axis direction. This ensures the selected reference frames have meaningful baselines for triangulation.

\subsection{Pose Estimation}
In real-world deployment, the odometry pose
$\mathbf{P}^{\mathrm{odom}}_t$ is affected by sensor noise and
accumulated drift. Such pose errors substantially degrade
multi-view depth estimation and reconstruction quality, as shown
in Fig.~\ref{fig:replica}. We therefore estimate a separate
reconstruction pose $\mathbf{P}_t$ by combining a two-view
geometry prior~\cite{leroy2024mast3r} with render-based
refinement.

\subsubsection{Pose Initialization}
MASt3R~\cite{leroy2024mast3r} learns rich two-view 3D reconstruction priors through large-scale training. Given two overlapping images, MASt3R
predicts pixel-level feature maps and pointmaps that encode their
relative geometry. For each consecutive keyframe pair
$(\mathbf{I}_{t-1},\mathbf{I}_t)$, we establish dense
correspondences using geometric consistency and local feature
similarity. The relative transformation
$\mathbf{T}_{t,t-1}$ is then estimated through nonlinear
least-squares optimization of directional ray consistency, which
is less sensitive to scale and pointmap depth errors than direct
depth alignment.

The initialized reconstruction pose is obtained by composing the
relative transformation with the previous estimate:
\begin{equation}
    \mathbf{P}^{m}_t
    =
    \mathbf{T}_{t,t-1}\mathbf{P}^{m}_{t-1},
\end{equation}
where the superscript $m$ denotes a pose in the MASt3R coordinate
system.

Pose predictions from two-view geometry priors exhibit scale ambiguity. Therefore, two-stage pose alignment is performed using the first 8 keyframes. We first rigidly align the predicted trajectory to the odometry coordinate system by enforcing the first frame to coincide:

\begin{equation}
\mathbf{T}_{\Delta}
=
\left(\mathbf{P}^{\mathrm{odom}}_0\right)^{-1}
\mathbf{P}^{m}_0.
\end{equation}
Subsequently, we estimate a similarity transformation consisting of a global scale $s$ and translation $\mathbf{t}$ by minimizing the $\ell_2$ distance between the camera centers of the two pose sequences. The resulting Sim(3) transformation is then applied to all poses predicted by two-view geometry:

\begin{equation}
\min_{s,\mathbf{t}}
\sum_{i=0}^{7}
\left\|
\mathbf{c}^{\mathrm{odom}}_i
-
\left(
s\,\mathbf{c}_i + \mathbf{t}
\right)
\right\|_2^2,
\end{equation}

\begin{equation}
\begin{aligned}
\mathbf{c}_i
&=
\operatorname{trans}\!\left(
    \mathbf{T}_{\Delta}
    \left(\mathbf{P}^{m}_i\right)^{-1}
\right), \\
\mathbf{c}^{\mathrm{odom}}_i
&=
\operatorname{trans}\!\left(
    \left(\mathbf{P}^{\mathrm{odom}}_i\right)^{-1}
\right),
\end{aligned}
\end{equation}
where trans(·) represents the translation component in extrinsic matrix.

For each subsequent new keyframe, we apply this Sim(3) transformation to the predicted pose $\mathbf{P}^{m}_t$, to obtain its pose in the real-world coordinate system $\widetilde{\mathbf{P}}_t$, thereby achieving alignment between the prediction and real-world scale.

\begin{figure}[t]
    \centering
    \includegraphics[width=0.45\textwidth]{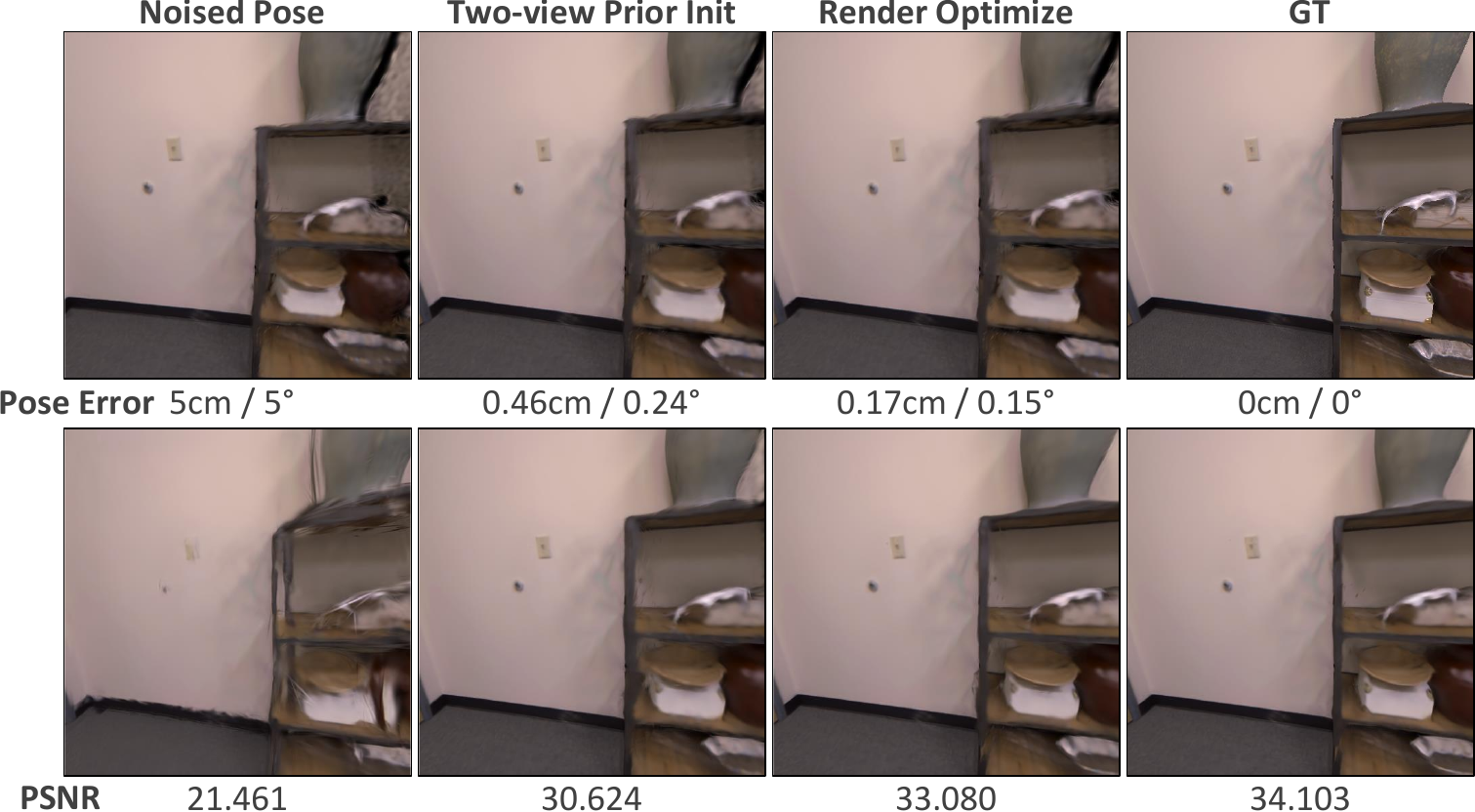}
    \caption{We selected one frame during the reconstruction process, injected 5cm/5° displacement noise, and compared the rendering results on the current Gaussian map using the initialized pose versus the optimized pose.}
    \label{fig:pose_opt}
    \vspace{-15pt}
\end{figure}

\subsubsection{Render-based Optimization}
Although the two-view prior provides a metric-aligned initialization
$\widetilde{\mathbf{P}}_t$, sequential pose composition still
accumulates errors. We therefore refine the pose against the current
Gaussian map following the differentiable rendering formulation
of~\cite{yu2025rgbonlygsslam}.

Specifically, we linearize the camera extrinsic matrix from the special Euclidean group $SE(3)$ to its corresponding Lie algebra $\mathfrak{se}(3)$. By integrating the gradient propagation through the pose parameters into the CUDA rendering pipeline of Gaussian Surfel\cite{dai2024high}, we initialize the pose variable $\mathbf{P}$ at
$\widetilde{\mathbf{P}}_t$ and minimize the photometric loss
\begin{equation}
\mathcal{L}_{\mathrm{pho}}(\mathbf{P})
=
\left\|
\mathcal{R}_{\mathrm{RGB}}
    (\mathcal{M}_g,\mathbf{P},\mathbf{K}_t)
-
\mathbf{I}_t
\right\|_1,
\end{equation}
where $\mathcal{R}_{\mathrm{RGB}}$ renders an RGB image of the
Gaussian map at pose $\mathbf{P}$ with intrinsics $\mathbf{K}_t$.

The optimized pose increment is propagated to the sequential
two-view estimator so that subsequent poses are initialized from
the refined state. During Gaussian map optimization, historical
keyframe poses are also refined using the photometric loss to reduce
trajectory inconsistency. As illustrated in Fig.~\ref{fig:pose_opt},
the refinement better aligns the input image with the current
Gaussian map, improving MVS consistency and Gaussian initialization.

\subsection{Hierarchical Path Planning}
\begin{figure}[t]
    \centering
    \includegraphics[width=0.45\textwidth]{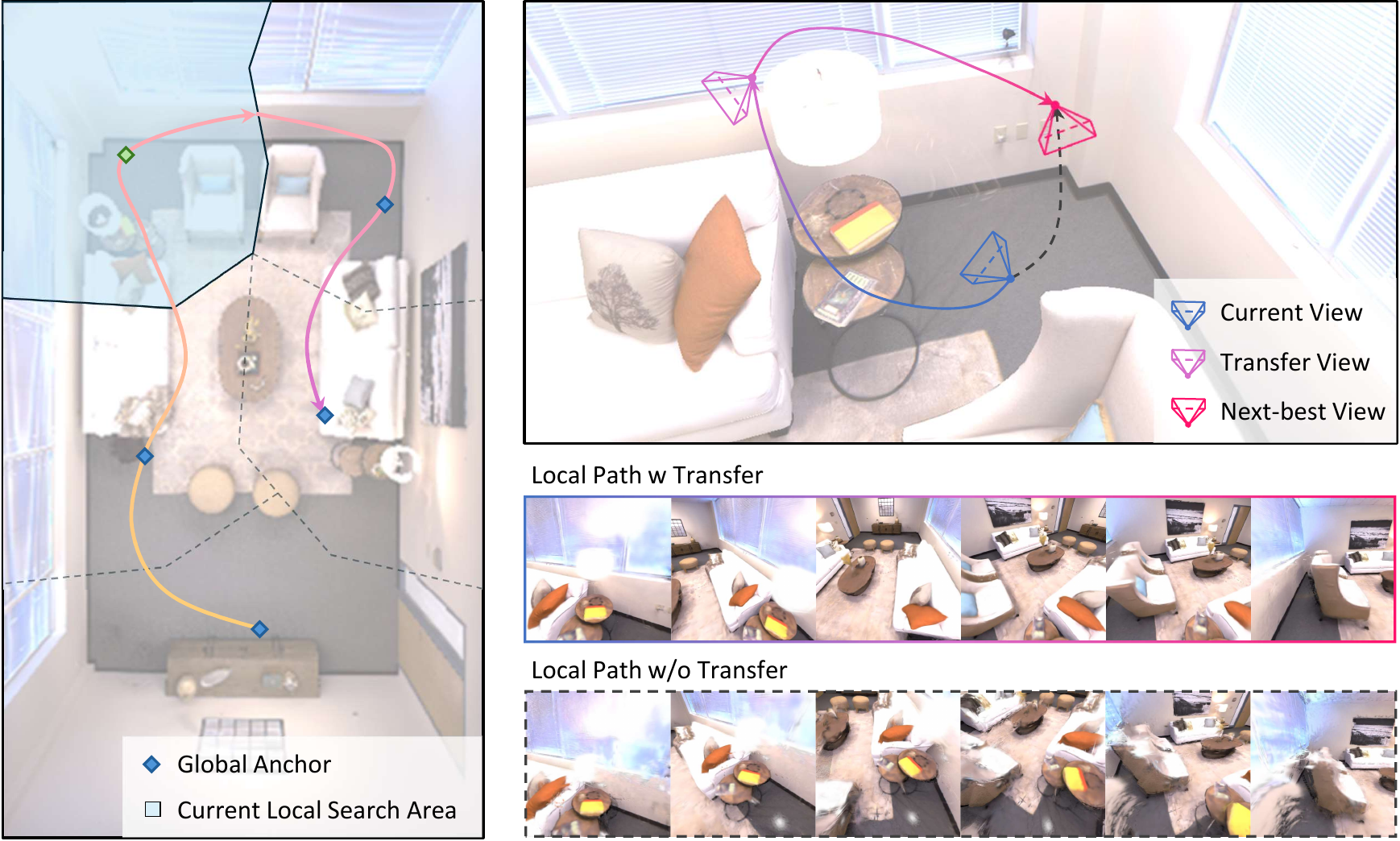}
    \caption{Visualization of our Hierarchical Path Planning. We demonstrate the rendering performance of direct interpolation versus adding a transfer view for the local path. When there is large rotation difference but small translation between the agent's current position and NBV, direct interpolation leads to insufficient baselines and covisible area, which severely degrades MVS depth prediction and thus impairs scene geometric reconstruction quality.}
    \vspace{-8pt}
    \label{fig:path}
\end{figure}

Scene exploration efficiency is a critical aspect of active reconstruction. ActiveGS and ActMVS both employ viewpoint sampling within action space to guide the agent toward unexplored regions. While this approach is efficient and straightforward, the lack of global guidance traps the agent in local optima, thereby missing unexplored areas distant from its current position. We propose Hierarchical Path Planning to achieve more efficient and complete exploration trajectories, as illustrated in Fig.~\ref{fig:path}.

\subsubsection{Anchored Global Path}

The planner begins with a coarse exploration stage to capture the scene structure. For a viewpoint $\mathbf{P}_i$ with yaw angle $\varphi_i$ and horizontal field of view $\varphi_{\mathrm{fov}}$, the observed yaw interval is
\begin{equation}
h_i =
\left(
\varphi_i-\frac{\varphi_{\mathrm{fov}}}{2},
\varphi_i+\frac{\varphi_{\mathrm{fov}}}{2}
\right),
\end{equation}
and the yaw coverage ratio is
\begin{equation}
r_{\mathrm{yaw}}
=
\frac{\left|\bigcup_i h_i\right|}{360^\circ}.
\end{equation}

At each reachable position, we select the yaw direction that maximizes the additional angular coverage and evaluate the resulting candidates by the number of visible unknown voxels.

Once $r_{\mathrm{yaw}}$ exceeds the coverage threshold
0.7, we use the observed voxel map
to obtain a coarse estimate of the scene structure. We then sample $m$ anchor positions
$\{\mathbf{A}_i\}_{i=0}^{m-1}$ using farthest point sampling, with $m$ adjusted according to the explored scene size. The voxel map is partitioned into corresponding Voronoi sub-regions
$\{\mathbf{V}_i\}_{i=0}^{m-1}$ for subsequent local search:

\begin{equation}
\mathbf{V}_i
=
\left\{
\vartheta_k \in \mathcal{M}_v
\;\middle|\;
i
=
\arg\min_{j}
\|\vartheta_k - \mathbf{A}_j\|_2
\right\}.
\end{equation}

Starting from the current UAV position, we solve a Traveling Salesman Problem (TSP)~\cite{papadimitriou1992tsp} over the anchors to determine their traversal order. The system then alternates between local NBV search and global transfer: when the stopping criterion in the current sub-region is reached, the planner proceeds to the next sub-region and searches for its next-best view.

\subsubsection{Sampling-Based Local Search}

Within each Voronoi sub-region $\mathbf{V}_i$, local search selects additional viewpoints to recover occluded geometry and improve reconstruction quality. Using unknown voxels as the sole measure of scene coverage, as in ActMVS, may overlook regions where coarse voxels are already marked as observed but the denser Gaussian map remains incomplete because of the resolution gap between gaussian and voxel map. This commonly occurs when distant observations produce sparse Gaussian primitives. We therefore augment the voxel-based exploration criterion with rendered opacity, which directly identifies poorly reconstructed image regions without introducing an additional scene representation.

We sparsely sample reachable positions within $\mathbf{V}_i$ and generate candidate viewpoints using 12 uniformly distributed yaw angles and 5 pitch angles at each position. For each candidate $\mathbf{x}$, we render the Gaussian depth and opacity maps and project the voxel centers into the image plane. For each candidate viewpoint $\mathbf{x}$, we compute the fraction
of pixels with rendered opacity below 0.2:
\begin{equation}
r_{\mathrm{opa}}(\mathbf{x})
=
\frac{
    \left|\left\{u \mid \mathbf{O}_{\mathbf{x}}(u) < 0.2\right\}\right|
}{
    |\mathbf{O}_{\mathbf{x}}|
},
\end{equation}
where $\mathbf{O}_{\mathbf{x}}$ is the rendered opacity map and
$|\mathbf{O}_{\mathbf{x}}|$ is its pixel count. We score each
candidate by combining its visible unknown voxel count with a
weighted opacity term capped at 10:
\begin{equation}
\mathrm{score}(\mathbf{x})
=
\lambda_a
\left|
    {M}_{\mathbf{x}} \cap \mathcal{M}_v^{\mathrm{(unk)}}
\right|
+
\min\!\left(\lambda_b\,r_{\mathrm{opa}}(\mathbf{x}),\,10\right),
\end{equation}
where ${M}_{\mathbf{x}}$ is computed as in
Eq.~\eqref{eq:mask}. We select the highest-scoring candidate
as the next-best view.

When the highest candidate score in the current sub-region falls
below $\epsilon_l$, the planner ends the local search and proceeds
to the next sub-region along the global path.

\subsubsection{Parallax-Aware Path Planning}
The parallax between viewpoints is a critical factor for MVS. Adjacent viewpoints require sufficient baseline to establish epipolar constraints, and the rotation between them should not be excessive to ensure adequate covisible regions, thereby enabling the prediction of consistent depth.

To ensure valid parallax for MVS, we define a minimum baseline $b_{\min}$ and a corresponding maximum allowable rotation $\delta_r$. This yields a minimum required path length between two viewpoints:
\begin{equation}
S_{\min}(\mathbf{P}_i,\mathbf{P}_j)
=
\frac{\Delta r(\mathbf{P}_i,\mathbf{P}_j)}{\delta_r}\,b_{\min},
\end{equation}
where $\Delta r$ is calculated from the angular distance between the optical axis directions of $\mathbf{P}_{i}$ and $\mathbf{P}_{j}$.

Let $\Delta d(\mathbf{P}_i,\mathbf{P}_n)$ denote the A* path length
from the current viewpoint $\mathbf{P}_i$ to the next-best view
$\mathbf{P}_n$. If
$\Delta d(\mathbf{P}_i,\mathbf{P}_n)
\geq S_{\min}(\mathbf{P}_i,\mathbf{P}_n)$,
we interpolate camera positions and orientations along this path.
Otherwise, we select a transfer view $\mathbf{P}_{\mathrm{tr}}$
that minimizes the total path length while satisfying the minimum
length requirement on each segment:
\begin{equation}
\begin{aligned}
\mathbf{P}_{\mathrm{tr}}
= \underset{\mathbf{Q}\in\mathcal{C}_i}{\arg\min}\quad
& \Delta d(\mathbf{P}_i,\mathbf{Q})
  + \Delta d(\mathbf{Q},\mathbf{P}_n) \\
\text{s.t.}\quad
& \Delta d(\mathbf{P}_i,\mathbf{Q})
  \geq S_{\min}(\mathbf{P}_i,\mathbf{Q}), \\
& \Delta d(\mathbf{Q},\mathbf{P}_n)
  \geq S_{\min}(\mathbf{Q},\mathbf{P}_n),
\end{aligned}
\end{equation}
where $\mathcal{C}_i$ is the set of candidate viewpoints sampled
at reachable positions in the current sub-region.

The final local path is then generated by interpolating positions along the local path and orientations via spherical linear interpolation, ensuring both adequate baseline and bounded inter-frame rotation for reliable MVS depth prediction.

\section{Experiments}\label{sec4}
\subsection{Evaluation}

\subsubsection{Implementation Details}
The occupancy grid $\mathcal{M}_v$ employs $20$~cm voxels.
Depth estimation employs MVSA~\cite{izquierdo2025mvsanywhere} at $512 \times 512$ resolution.
Spatial-angular constraints are set with baseline thresholds $\delta_{\min} = 0.1$~m, $\delta_{\max} = 0.5$~m, and angular bounds $\theta_{\min} = 0^\circ$, $\theta_{\max} = 25^\circ$. Correlation parameters $\lambda_1 = 1.0$ and $\lambda_2 = 0.1$ prioritize covisible voxel count over camera baseline, with voxel overlap threshold $\epsilon = 50$ voxels preventing degenerate pairs. For each input frame, we select the top-16 reference frames based on the correlation scores.

For render-based pose optimization, we use the Adam optimizer with translation learning rate of $3 \times 10^{-3}$ and rotation learning rate of $1 \times 10^{-3}$. Refinement stops when the $\ell_2$ norm of the pose update $\tau$
falls below $10^{-4}$ for three consecutive iterations or when
the iteration count reaches 120.

For path planning, the minimum baseline between two viewpoints $b_{\min} = 0.08$m with corresponding maximum rotation $\delta_r = 4^\circ$. Local search stop threshold $\epsilon_l$ is set to 1. We set $\lambda_a = 1$ and $\lambda_b = 100$ for viewpoint score.

We conduct experiments of all methods on an NVIDIA L40 48GB GPU with Intel Xeon Platinum 8370C 2.80GHz CPU.

\subsubsection{Baselines and Protocols}
We compare ActMVS++ with two RGB-D baselines, ActiveGS~\cite{jin2025activegs} and NARUTO~\cite{feng2024naruto},
and our monocular baseline, ActMVS~\cite{pu2026actmvs}. We evaluate all methods in the
Habitat simulator~\cite{savva2019habitat} on eight scenes from
Replica~\cite{straub2019replica}, using a $90^\circ$ field of view
and an image resolution of $512 \times 512$.

For the Replica comparison in Table~II, we ran all four methods on
the same hardware with matched per-scene time budgets. In each scene,
we ran ActMVS++ until its planner completed exploration of all
sub-regions. We then allotted ActiveGS, NARUTO, and ActMVS the same
amount of time that ActMVS++ had spent on online exploration and
mapping in that scene. For all methods, final mesh extraction
and reconstruction quality evaluation took place after timing ended.

\noindent\textbf{Simulated odometry drift.}
Following prior work on synthetic pose drift~\cite{mostegel2021overlap, lin2025acoustic},
we perturb the relative motion between successive camera poses and
accumulate the perturbed motions to generate the odometry trajectory.
Let $\mathbf{T}^{\mathrm{gt}}_k$ denote the ground-truth camera-to-world
pose at step $k$. Starting from
$\widetilde{\mathbf{T}}_0=\mathbf{T}^{\mathrm{gt}}_0$, we compute
\begin{equation}
\begin{aligned}
\widetilde{\mathbf{T}}_k
&= \widetilde{\mathbf{T}}_{k-1}
   \bigl(\mathbf{T}^{\mathrm{gt}}_{k-1}\bigr)^{-1}
   \mathbf{T}^{\mathrm{gt}}_k
   \exp\!\bigl(\widehat{\boldsymbol{\epsilon}}_k\bigr), \\
\boldsymbol{\epsilon}_k
&\sim \mathcal{N}\!\left(\mathbf{0},\,
   \kappa^2 \Delta t_k \mathbf{Q}\right),
\end{aligned}
\label{eq:odometry_drift}
\end{equation}
where $\mathbf{Q}=\operatorname{diag}
(\sigma_p^2\mathbf{I}_3,\sigma_r^2\mathbf{I}_3)$ sets the translational
and rotational noise intensities. The perturbations are sampled
independently at each step, so their effects accumulate along the
trajectory. We compute the elapsed simulated motion time $\Delta t_k$
as the larger of the times required for translation and rotation at
reference speeds of $1\,\mathrm{m/s}$ and $30^\circ/\mathrm{s}$,
respectively.

To calibrate the drift model, we ran VINS-Mono~\cite{qin2018vins}
on simulated camera and IMU data from 12 UAV flights of comparable
duration in similar indoor scenes in AirSim. For each flight, we
compared the VIO poses with the simulator-provided ground-truth poses
at corresponding timestamps to measure translational and rotational
drift as a function of elapsed flight time. We used the mean drift
magnitudes across the 12 flights as a reference and selected nominal
noise intensities of $\sigma_p=0.0005\,\mathrm{m}/\sqrt{\mathrm{s}}$
and $\sigma_r=0.29^\circ/\sqrt{\mathrm{s}}$ to reproduce comparable
drift magnitudes over similar time intervals.

We evaluated all methods using the same motion-time convention at
three drift levels. We used ground-truth poses for $\kappa=0$ and
the calibrated noise intensities for $\kappa=1$. For $\kappa=1.5$,
we scaled the standard deviations of both the translational and
rotational perturbations by a factor of 1.5.

\noindent\textbf{Evaluation metrics.}
We evaluate novel-view rendering using PSNR, SSIM, and LPIPS, and
mesh reconstruction using accuracy (Acc) and completion (Comp),
both reported in centimeters. For pose evaluation, we align each
estimated trajectory with ground truth using a Sim(3) transformation
and report the root mean square absolute trajectory error (ATE) and
relative pose error (RPE).

\begin{table}[t]
\centering
\footnotesize
\setlength{\tabcolsep}{1pt}
\begin{tabular}{l l c c c c c}
\toprule
Noise & Method & PSNR $\uparrow$ & SSIM $\uparrow$ & LPIPS $\downarrow$ & Acc $\downarrow$ & Comp $\downarrow$ \\
\midrule
\multirow{4}{*}{$0$}
& NARUTO$^{*}$   & 27.734 & 0.828 & 0.307 & 6.749 & \textbf{1.166} \\
& ActiveGS$^{*}$ & \textbf{29.683} & \textbf{0.897} & \underline{0.176} & \textbf{1.036} & \underline{1.235} \\
\cmidrule(l){2-7}
& ActMVS        & 28.158 & 0.879 & 0.212 & 2.359 & 2.849 \\
& ActMVS++      & \underline{29.263} & \underline{0.890} & \textbf{0.169} & \underline{1.904} & 2.524 \\
\specialrule{0.8pt}{3pt}{3pt}
\multirow{4}{*}{$1\times$}
& NARUTO$^{*}$   & 17.197 & 0.697 & 0.538 & 20.880 & 9.544 \\
& ActiveGS$^{*}$ & 16.970 & 0.688 & 0.518 & 13.562 & 10.353 \\
\cmidrule(l){2-7}
& ActMVS        & \underline{18.036} & \underline{0.728} & \underline{0.482} & \underline{10.974} & \underline{8.915} \\
& ActMVS++      & \textbf{27.554} & \textbf{0.859} & \textbf{0.222} & \textbf{4.186} & \textbf{4.470} \\
\specialrule{0.8pt}{3pt}{3pt}
\multirow{4}{*}{$1.5\times$}
& NARUTO$^{*}$   & \underline{16.762} & 0.681 & 0.559 & 33.588 & \underline{9.513} \\
& ActiveGS$^{*}$ & 15.686 & 0.656 & 0.549 & 18.994 & 13.584 \\
\cmidrule(l){2-7}
& ActMVS        & 16.642 & \underline{0.697} & \underline{0.529} & \underline{15.801} & 11.352 \\
& ActMVS++      & \textbf{27.442} & \textbf{0.858} & \textbf{0.221} & \textbf{5.734} & \textbf{4.435} \\
\bottomrule
\end{tabular}
\vspace{1mm}
\caption{Average results over eight Replica scenes at three odometry noise
levels. Acc and Comp are reported in centimeters. Within each noise level,
the best available result is shown in bold and the second best is underlined.
$^{*}$ indicates methods using \textbf{RGB-D} input.}
\label{tab:replica_noise_avg}
\end{table}

\begin{table}[t]
\centering
\footnotesize
\setlength{\tabcolsep}{4pt}
\begin{tabular}{@{}lcccc@{}}
\toprule
& \multicolumn{2}{c}{$1\times$ drift}
& \multicolumn{2}{c}{$1.5\times$ drift} \\
\cmidrule(lr){2-3}\cmidrule(l){4-5}
Metric $\downarrow$
& Odometry & ActMVS++ & Odometry & ActMVS++ \\
\midrule
ATE (cm)       & 6.049 & \textbf{3.510}  & 9.028 & \textbf{2.949}  \\
ATE ($^\circ$) & 1.772 & \textbf{1.125} & 3.284 & \textbf{0.855} \\
\midrule
RPE (cm)       & \textbf{0.075}  & 0.939  & \textbf{0.101} & 0.728  \\
RPE ($^\circ$) & \textbf{0.224} & 0.312 & 0.330 & \textbf{0.265} \\
\bottomrule
\end{tabular}
\caption{Pose errors of the input odometry and ActMVS++ reconstruction
trajectories on Replica under simulated drift.}
\label{tab:replica_pose}
\end{table}

\subsubsection{Quantitative Evaluation}
Table~\ref{tab:replica_noise_avg} reports reconstruction quality
averaged over eight Replica scenes. For each scene and drift level,
we average the results over three runs
with different random seeds. Rendering quality is evaluated
on 1,000 randomly sampled novel viewpoints per scene. With
ground-truth odometry, ActMVS++ outperforms ActMVS on all five
metrics and achieves the lowest LPIPS among all four methods.
Under both simulated drift levels, ActMVS++ achieves the best
results across all rendering and mesh metrics. Its mean PSNR reaches
27.55~dB at $1\times$ drift and 27.44~dB at $1.5\times$ drift,
compared with 18.04~dB and 16.76~dB, respectively, for the
best-performing baseline at each level.

Table~\ref{tab:replica_pose} reports the average of the per-scene RMSEs after
Sim(3) alignment. ActMVS++ reduces translational ATE from 6.05 to
3.51~cm at $1\times$ drift and from 9.03 to 2.95~cm at $1.5\times$
drift, and also reduces rotational ATE at both levels. The input
odometry retains lower translational RPE because adjacent poses share
the accumulated drift, leaving only the current motion perturbation
in their relative pose.

\subsubsection{Qualitative Evaluation}
Fig.~\ref{fig:replica} shows results for all eight Replica scenes.
The curves on the left show per-scene novel-view PSNR averaged over
three runs with ground-truth poses and at $1\times$ and $1.5\times$
odometry drift. ActMVS++ achieves higher PSNR than all three baselines
in every scene at both drift levels. At $1\times$ drift, the center
panels compare RGB and depth renderings from the same test viewpoint
in each scene. ActMVS++ preserves furniture outlines and other image
details that appear blurred in the baseline renderings. The right
panels show the scene meshes reconstructed by ActMVS++ at the same
$1\times$ drift level.
\begin{table}[t]
\centering
\footnotesize
\setlength{\tabcolsep}{3pt}
\begin{tabular}{@{}lccccc@{}}
\toprule
& \multicolumn{3}{c}{Held-out rendering}
& \multicolumn{2}{c}{Pose error vs.\ COLMAP} \\
\cmidrule(lr){2-4}\cmidrule(l){5-6}
Sequence & PSNR $\uparrow$ & SSIM $\uparrow$ & LPIPS $\downarrow$
         & ATE(cm/°) $\downarrow$ & RPE(cm/°) $\downarrow$ \\
\midrule
meeting room & 24.718 & 0.803 & 0.349 & 6.299 / 1.510 & 2.021 / 0.376 \\
office & 25.010 & 0.806 & 0.423 & 10.812 / 2.861 & 2.638 / 0.477 \\
\bottomrule
\end{tabular}
\vspace{1mm}
\caption{Held-out rendering quality and keyframe pose errors relative
to COLMAP on two real-world UAV sequences.}
\label{tab:real_quantitative}
\end{table}

\begin{figure}[t]
    \centering
    \includegraphics[width=0.45\textwidth]{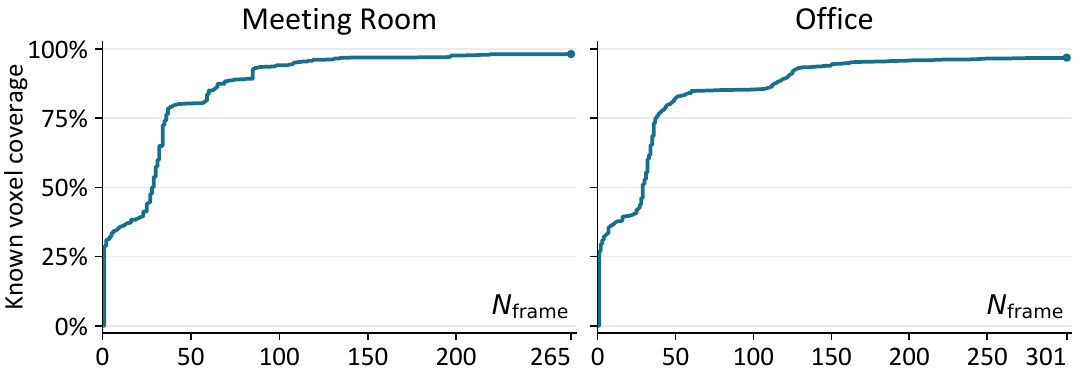}
    \caption{Fraction of known voxels within the evaluation bounds as
keyframes are integrated during the two UAV flights.}
    \label{fig:coverage_real}
    \vspace{-10pt}
\end{figure}

\begin{table}[t]
\centering
\footnotesize
\setlength{\tabcolsep}{6pt}
\begin{tabular}{l c}
\toprule
Module & Runtime (ms) \\
\midrule
UAV flight & 2317.51 \\
Network delay & 12.14 \\
MASt3R prediction & 165.94\\
Pose optimization & 1184.30\\
MVSA inference & 196.96 \\
GS training & 1260.09 \\
\bottomrule
\end{tabular}
\vspace{1mm}
\caption{Per-keyframe runtime analysis of different modules.}
\label{tab:runtime_analysis}
\end{table}

\subsubsection{UAV Experiments in Simulation and Real World}
\begin{figure*}[ht]
    \centering
    \includegraphics[width=0.9\textwidth]{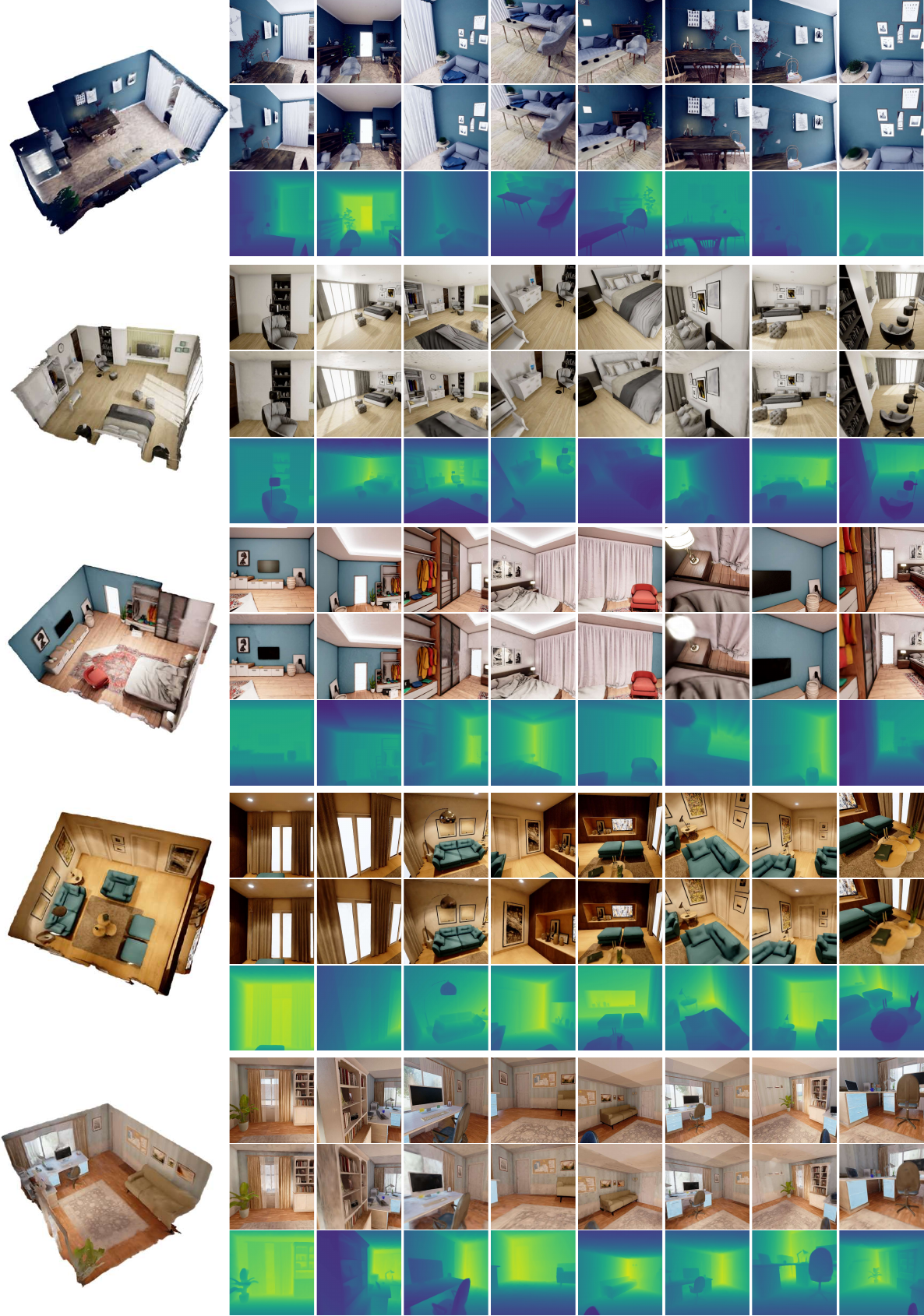}
    \caption{Novel view synthesis and mesh results of UAV deployment in AirSim simulation. For each scene, first row shows the Ground Truth image captured by UAV gimbal camera, the second and the third row demonstrate RGB and depth rendered by 3DGS.}
    \label{fig:airsim}
    \vspace{-15pt}
\end{figure*}

AirSim simulator provides high-quality scenes and realistic physical simulation for quadrotors. In AirSim, we use a UAV equipped with PX4 flight control to capture images, with a gimbal camera resolution of $640 \times 480$ and a FOV of $90^\circ \times 73.74^\circ$. For camera poses, we employ VINS-Mono~\cite{qin2018vins} for localization based on simulated camera images and Inertial Measurement Unit (IMU) data. Fig.~\ref{fig:airsim} shows the reconstructed mesh and novel-view RGB-D renderings.

\begin{figure*}[ht]
    \centering
    \includegraphics[width=0.9\textwidth]{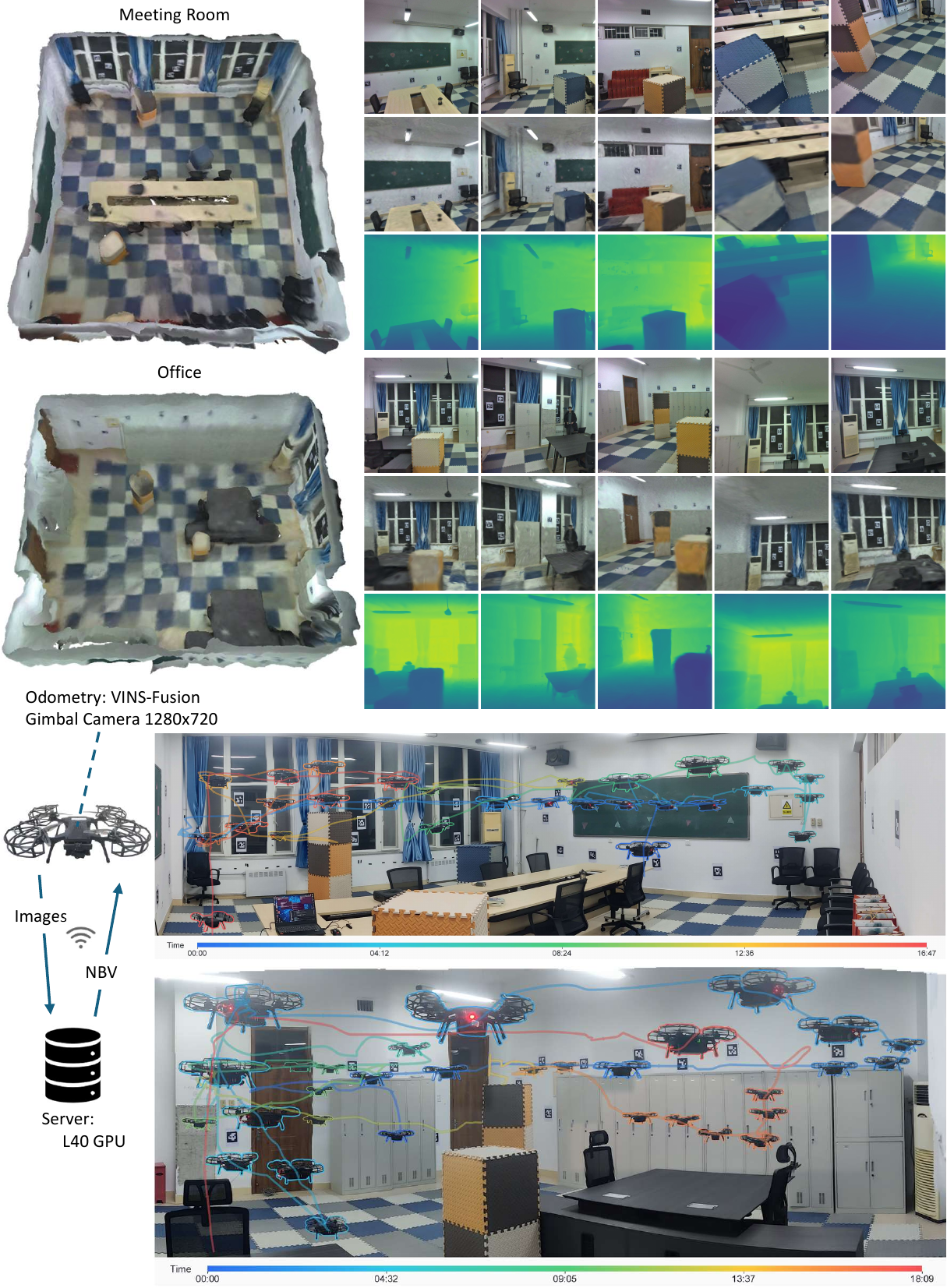}
    \caption{Real-world UAV deployment in the meeting room and office.
The upper panels show the reconstructed mesh of each scene on the left.
On the right, each column shows a UAV camera image, the corresponding
rendered RGB image, and rendered depth from top to bottom.
The lower panels show the UAV--server setup and composite images of
the two flights. Colors indicate elapsed video time (min:s) along each flight path.}
    \label{fig:deploy}
    \vspace{-15pt}
\end{figure*}

We deploy ActMVS++ on a PX4-based UAV equipped with a front-facing
camera and a gimbal-mounted camera. VINS-Fusion~\cite{qin2019vins-fusion}
provides onboard odometry for navigation. The gimbal camera captures
$1280 \times 720$ images with a field of view of $88^\circ \times 57^\circ$
and a pitch range of $-80^\circ$ to $15^\circ$. Because the GPU memory
required for reconstruction exceeds the capacity of the onboard computer,
a server equipped with a single NVIDIA L40 GPU receives keyframes and
returns planned waypoints over Wi-Fi using Flask. The recorded UAV flights lasted 1037~s in the 73.8~m$^2$ meeting
room and 1072~s in the 71.3~m$^2$ office. We compute exploration coverage
using the optimized poses and MVSA depth maps recorded for all
keyframes during each flight. Fig.~\ref{fig:coverage_real} shows the
fraction of 20\,cm voxels classified as free or occupied within each
scene's fixed bounding box as keyframes are integrated. By the end of
exploration, coverage reached 98.18\% in the meeting room and 96.88\%
in the office. Fig.~\ref{fig:deploy} shows the reconstructed meshes, rendered RGB-D
views, and UAV flight paths in both scenes.

To evaluate held-out rendering quality and reconstruction pose accuracy,
we replay the recorded sequences with approximately 10\% of the
keyframes excluded from mapping. In the meeting room, we use
238 keyframes for mapping and 27 for evaluation. The corresponding
counts in the office are 271 and 30. After test-time refinement of
the held-out camera poses, mean PSNR reaches 24.718~dB in the meeting
room and 25.010~dB in the office (Table~\ref{tab:real_quantitative}).
For pose evaluation, we estimate an offline COLMAP reference trajectory
using only the mapping keyframes from each sequence. After per-sequence
$\mathrm{Sim}(3)$ alignment to the reference, translational ATE is
6.299~cm in the meeting room and 10.812~cm in the office.
Translational RPE between consecutive mapping keyframes is 2.021~cm
and 2.638~cm, respectively, with rotational RPE below $0.5^\circ$
in both scenes.

\subsubsection{Runtime Analysis}

At $1\times$ odometry drift, ActMVS++ spent an average of 678.6~s
per scene on online exploration and mapping across the 8 Replica
scenes (Table~\ref{tab:ablation}). Table~V reports the durations of individual stages during
UAV deployment. The server updates the reconstruction at keyframe
rate, while onboard VIO provides state estimates for flight control. These timings are for the default ActMVS++ configuration, which uses
predicted MVS depths directly in both simulation and deployment.
Tables~VI and~VII separately evaluate the effect of enabling global
depth optimization.

\begin{table}[t]
\centering
\footnotesize
\setlength{\tabcolsep}{2.35pt}
\begin{tabular}{l c c c c c c}
\toprule
Method & PSNR $\uparrow$ & SSIM $\uparrow$ & LPIPS $\downarrow$
       & Acc $\downarrow$ & Comp $\downarrow$ & Time (s) $\downarrow$ \\
\midrule
Ours (full)      & \textbf{27.554} & \textbf{0.859} & \textbf{0.222}
                 & 4.186 & \textbf{4.470} & 678.6 \\
w/o Path         & 25.029 & 0.816 & 0.269 & 6.582 & 6.929 & 556.7 \\
w/o Pose         & 19.920 & 0.759 & 0.389 & 5.700 & 4.753 & 411.9 \\
w/o Path \& Pose & 19.772 & 0.758 & 0.398 & 7.061 & 5.535 & \textbf{316.1} \\
Ours + OPT & 27.349 & 0.855 & 0.224 & \textbf{3.963} & 4.525 & 777.9 \\
\bottomrule
\end{tabular}
\vspace{1mm}
\caption{Module ablation on Replica under $1\times$ odometry drift
with matched keyframe budgets. Acc and Comp are in cm.}
\label{tab:ablation}
\end{table}

\begin{table}[t]
\centering
\footnotesize
\setlength{\tabcolsep}{2.75pt}
\begin{tabular}{l c c c c c}
\toprule
Method & ATE (cm/$^\circ$) & RPE (cm/$^\circ$)
& PSNR $\uparrow$ & SSIM $\uparrow$ & LPIPS $\downarrow$ \\
\midrule
VINS
& 7.812 / 2.274 & 1.901 / 0.339
& 22.664 & 0.729 & 0.357  \\
VINS+render
& 6.734 / 2.732 & 1.812 / 0.428
& 24.437 & 0.781 & 0.275 \\
MASt3R only
& 12.746 / 2.376 & 1.156 / \textbf{0.152}
& 22.084 & 0.723 & 0.315  \\
Ours
& \textbf{3.390} / \textbf{0.542} & \textbf{0.741} / \underline{0.165}
& \textbf{26.938} & \textbf{0.842} & \textbf{0.211} \\
Ours + OPT
& \underline{5.497} / \underline{0.871} & \underline{0.858} / 0.202
& \underline{25.760} & \underline{0.823} & \underline{0.234}  \\
\bottomrule
\end{tabular}
\vspace{1mm}
\caption{Pose estimation ablation on identical AirSim trajectories.}
\label{tab:pose_ablation}
\end{table}

\begin{figure}[t]
    \centering
    \includegraphics[width=0.45\textwidth]{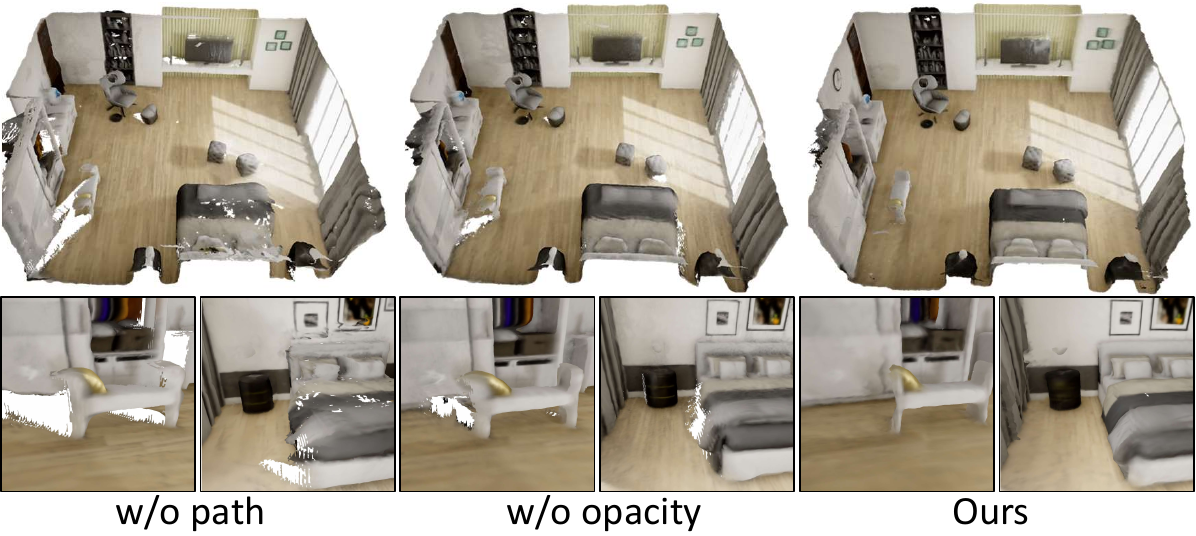}
    \caption{Planning ablations in AirSim with VINS odometry for
navigation. Reconstructed meshes are shown above and enlarged
local details below.}
    \label{fig:ablation}
    \vspace{-10pt}
\end{figure}

\begin{figure}[t]
    \centering
    \includegraphics[width=0.45\textwidth]{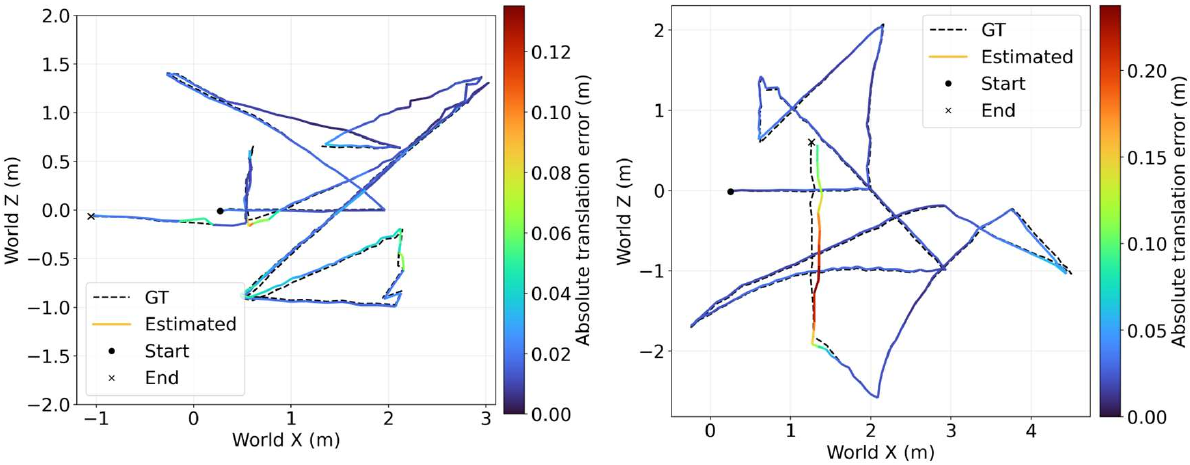}
    \caption{Estimated camera trajectories in AirSim.}
    \label{fig:traj}
    \vspace{-10pt}
\end{figure}

\section{Ablation Studies}
\noindent\textbf{Module ablation.}
Table~\ref{tab:ablation} reports results under $1\times$ odometry
drift, averaged over three runs per scene across eight Replica scenes.
In each scene, all variants use the same keyframe budget as full
ActMVS++ and the same 1,000 test views. The \emph{w/o Path} variant
replaces hierarchical planning with local viewpoint sampling from
ActMVS~\cite{pu2026actmvs} while retaining the opacity-aware score
of ActMVS++. The \emph{w/o Pose} variant uses odometry poses directly
for reconstruction, disabling both two-view initialization and
render-based pose refinement. The \emph{w/o Path \& Pose} variant
combines these changes.

\begin{figure*}[ht]
    \centering
    \includegraphics[width=0.95\textwidth]{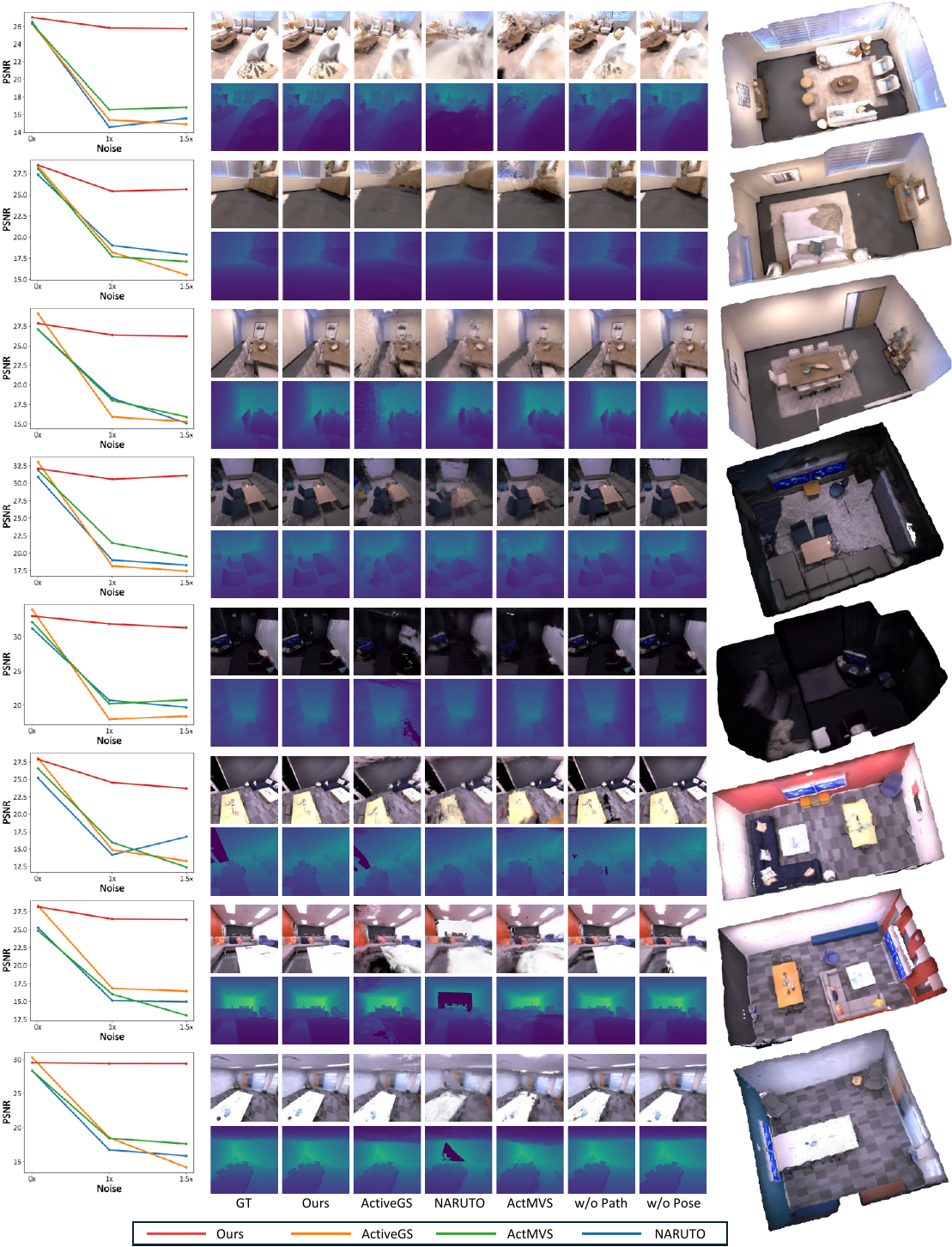}
    \caption{Reconstruction results on Replica. Left: per-scene PSNR at
three odometry drift levels, averaged over three runs. Center: novel-view
renderings from the same test viewpoint in each scene. Right:
reconstructed meshes. Renderings and meshes are shown at $1\times$ drift.}
    \label{fig:replica}
    \vspace{-15pt}
\end{figure*}

At the same keyframe budget, hierarchical planning reduces mean mesh
completion error from 6.93 to 4.47\,cm. Gaps left by local sampling
are particularly visible in \texttt{office2} and \texttt{office3}
(Fig.~\ref{fig:replica}). Using odometry poses directly produces
visibly blurrier renderings and the largest PSNR drop among the
single-module ablations (7.63\,dB).

The final row of Table~\ref{tab:ablation} evaluates the global depth
optimization introduced in ActMVS. Enabling it (\emph{Ours + OPT})
reduces mean mesh accuracy error by 0.22\,cm and increases online
exploration and mapping time by 14.6\%, with little change in
rendering quality or mesh completion. Given this trade-off, the
default ActMVS++ configuration uses predicted MVS depths directly
for map updates in both simulation and real-world UAV deployment.

\begin{table}[t]
\centering
\footnotesize
\setlength{\tabcolsep}{3pt}
\begin{tabular}{@{}cc ccccc@{}}
\toprule
$\lambda_b$ & $\delta_r$ & PSNR $\uparrow$ & SSIM $\uparrow$
& LPIPS $\downarrow$ & Acc $\downarrow$ & Comp $\downarrow$ \\
\midrule
100  & $4^\circ$ & \textbf{27.554} & \textbf{0.859} & \textbf{0.222}
                 & \textbf{4.186} & \textbf{4.470} \\
\midrule
10   & $4^\circ$ & 25.890 & 0.829 & 0.263 & 5.560 & 6.604 \\
1000 & $4^\circ$ & 27.125 & 0.852 & 0.230 & 4.430 & 4.580 \\
\midrule
100  & $1^\circ$ & 25.765 & 0.835 & 0.248 & 4.300 & 4.980 \\
100  & $8^\circ$ & 26.022 & 0.838 & 0.247 & 4.653 & 4.697 \\
\bottomrule
\end{tabular}
\caption{Planner sensitivity on Replica. The first row is the
default. Acc and Comp are in cm.}
\label{tab:planner_sensitivity}
\end{table}

\begin{table}[t]
\centering
\footnotesize
\setlength{\tabcolsep}{3pt}
\begin{tabular}{l l c c}
\toprule
Texture group & Pose & ATE (cm/$^\circ$) & RPE (cm/$^\circ$) \\
\midrule
Low texture & Odometry & \textbf{5.726} / \textbf{1.596} & \textbf{0.078} / \textbf{0.236} \\
Low texture & Pre-render & 6.377 / 2.077 & 1.968 / 0.992 \\
Low texture & Post-render & 6.046 / 2.060 & 1.865 / 0.987 \\
Remaining frames & Odometry & 7.121 / 1.864 & \textbf{0.089} / 0.221 \\
Remaining frames & Pre-render & 2.989 / 0.979 & 0.718 / 0.216 \\
Remaining frames & Post-render & \textbf{2.882} / \textbf{0.965} & 0.612 / \textbf{0.182} \\
\bottomrule
\end{tabular}
\caption{Keyframe pose errors by texture group on Replica under
$1\times$ odometry drift. Values are pooled RMSEs.}
\label{tab:replica_texture_ate_rpe}
\end{table}

\begin{figure}[t]
    \centering
    \includegraphics[width=0.45\textwidth]{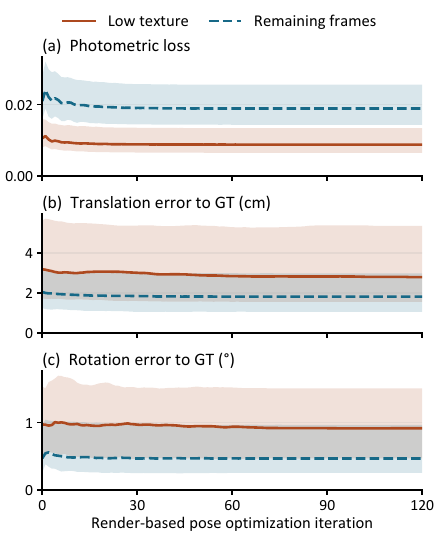}
    \caption{Render-based pose refinement by texture group. Lines
show medians and bands show interquartile ranges. The final
value is carried forward for frames that stop early.}
    \label{fig:convergence}
    \vspace{-10pt}
\end{figure}

Fig.~\ref{fig:ablation} compares the meshes from three online
exploration runs in the same AirSim scene, all using VINS odometry
for navigation. Alongside full ActMVS++ and \emph{w/o Path}, we
evaluate \emph{w/o Opacity}, which retains hierarchical planning
and scores candidate views using only the number of visible unknown
voxels. The close-ups show gaps along the left wall with
\emph{w/o Path} and holes near the bed with \emph{w/o Opacity}.

\noindent\textbf{Pose estimation on fixed AirSim trajectories.}
Table~\ref{tab:pose_ablation} compares four pose configurations on
three UAV trajectories recorded in each of five AirSim scenes using
VINS odometry for navigation. For each trajectory, all configurations
use the same ordered RGB keyframes for reconstruction and the same
200 test views for rendering evaluation. We evaluate VINS odometry
and MASt3R two-view estimates, each with and without render-based
pose refinement. The four variants use raw VINS
poses (\textit{VINS}), VINS poses with render-based refinement (\textit{VINS+render}), MASt3R poses
alone (\textit{MASt3R only}), and MASt3R initialization with render-based refinement
(\textit{Ours}), respectively. In the raw VINS baseline, the
odometry poses remain fixed throughout reconstruction.

Compared with raw VINS poses, full ActMVS++ reduces mean translational
ATE from 7.81 to 3.39\,cm. Refining VINS poses directly improves
rendering quality, and using MASt3R initialization with the same
refinement yields a further 2.50\,dB gain in PSNR. MASt3R alone gives
the lowest rotational RPE but the highest translational ATE among
the four configurations. On the fixed AirSim trajectories, enabling global depth optimization
in full ActMVS++ (\textit{Ours + OPT}) modestly degrades novel-view
rendering quality. A possible
explanation is that the depth alignment used in ActMVS relies on
accurate relative poses to project 3D points between views. With
accumulated odometry drift, residual errors in the reconstruction
poses can shift these projections onto different surfaces. Enforcing
depth agreement at such locations may therefore provide less benefit
for cross-view consistency than in the original ActMVS evaluation
with ground-truth poses.

Fig.~\ref{fig:traj} shows one flight from each of two AirSim scenes.
After $\mathrm{Sim}(3)$ alignment to simulator ground truth, we plot
the ground-truth and optimized keyframe trajectories in the world
$X$--$Z$ plane. Color indicates the 3D translation error at each
estimated keyframe. Both estimates follow the overall flight paths,
with the largest deviations confined to short segments.

\noindent\textbf{Sensitivity of planning parameters.}
Under $1\times$ odometry drift, we varied one parameter at a time
and reran online exploration with matched per-scene keyframe budgets.
Table~\ref{tab:planner_sensitivity} averages three runs per setting
within each scene and weights all eight Replica scenes equally.

For $\lambda_b=10$, 100, and 1000, the opacity term reaches its cap
when low-opacity pixels cover 100\%, 10\%, and 1\% of the image,
respectively. Reducing the default weight from 100 to 10 causes a
larger drop in PSNR and a larger increase in mesh completion error
than raising it to 1000. With the interpolation baseline fixed at
0.08\,m, a smaller $\delta_r$ requires a longer path for the same
change in viewing direction, making transfer views easier to trigger.
Among the three thresholds tested ($1^\circ$, $4^\circ$, and
$8^\circ$), the default $4^\circ$ yields the highest mean PSNR and
the lowest mean mesh accuracy and completion errors.

\noindent\textbf{Pose refinement under low texture.}
We replay one trajectory collected by the full system in each of
the eight Replica scenes under $1\times$ odometry drift. To
characterize image texture, we compute the gradient magnitude
using a $3\times3$ Sobel operator on each grayscale keyframe.
We divide the image into an $8\times8$ grid and use the median
of the 64 cell-wise mean gradient magnitudes as the frame score.
The lowest-scoring quartile among all 2,374 keyframes defines
the low-texture group. After excluding the eight bootstrap
keyframes per scene, 586 low-texture and 1,724 remaining
keyframes enter the comparison.

Table~\ref{tab:replica_texture_ate_rpe} compares input odometry
with the reconstruction pose immediately before and after
render-based refinement of the same keyframe. The post-render
pose is recorded before subsequent updates to historical poses.
For each scene, we align the complete odometry and post-render
trajectories separately to ground truth using Sim(3). The
pre-render poses and all intermediate iterates share the
post-render alignment. We then pool errors within each texture
group. For adjacent pairs, we group RPE by the second frame's texture.

Low-texture frames already have larger errors at initialization.
Refinement lowers their translational ATE from 6.377 to 6.046\,cm, still above the odometry ATE of 5.726\,cm.
On the remaining frames, post-render translational ATE is
2.882\,cm, compared with 7.121\,cm for odometry. All evaluated
frames returned valid poses. After refinement, 56 of 586
low-texture frames (9.6\%) exceeded 10\,cm in translation or
$3^\circ$ in rotation, compared with 29 of 1,724 remaining
frames (1.7\%).

Fig.~\ref{fig:convergence} shows how the photometric loss
and pose errors evolve during refinement. The low-texture group
has a lower median photometric loss throughout optimization,
despite its larger median translation and rotation errors.
Median stopping times are similar (65 versus 62 iterations),
but 9.0\% of low-texture frames reach the 120-iteration limit,
compared with 0.6\% of the remaining frames.

\section{Limitations}\label{sec6}
\begin{figure}[t]
    \centering
    \includegraphics[width=0.45\textwidth]{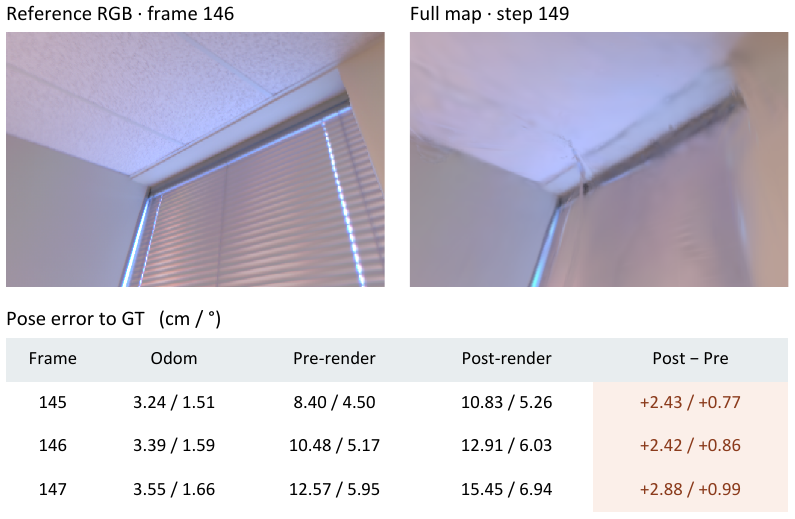}
    \caption{Pose refinement failure in Replica \textit{room1}.
Top: reference image at frame~146 and map rendering at step~149.
Bottom: odometry and reconstruction pose errors relative to
ground truth for frame 145-147, before and after refinement
of the reconstruction poses.}
    \label{fig:failure}
    \vspace{-10pt}
\end{figure}

Render-based pose refinement relies on visible image structure
to constrain the camera pose against the current map.
Fig.~\ref{fig:failure} illustrates this limitation in Replica
\textit{room1}, where a nearly uniform ceiling occupies much of
three consecutive views. On all three frames, the two-view
initialization is less accurate than the input odometry, and
refinement further increases both translation and rotation error.
For frame~146, the photometric loss decreases from 0.0146 to
0.0139 even as the translation error increases from 10.48 to
12.91\,cm. The map rendering at step~149 also shows a blurred
window boundary and poorly resolved blinds. This example shows
that, in weakly textured views, closer photometric agreement
with the map can accompany a less accurate pose. Motion blur can obscure image details needed for two-view pose
initialization and MVS depth estimation. Repetitive patterns can
yield plausible but incorrect cross-view correspondences, while
changes in illumination can introduce photometric residuals even
at the correct pose.

Deployment is also limited by the cost of processing each
keyframe. Pose refinement, MVS inference, and Gaussian-map
optimization contribute to latency, while the need for sufficient
baseline and view overlap can require additional keyframes along
the flight path. Both factors increase reconstruction time in
larger environments. The current implementation also relies on
a server-side GPU for mapping and therefore requires a stable
wireless link. Future work will focus on detecting poorly
constrained pose updates and reducing the computational and
memory requirements for onboard reconstruction.

\section{Conclusion}\label{sec7}
ActMVS++ extends the monocular MVS mapping pipeline of ActMVS to
support closed-loop reconstruction on UAVs. It uses onboard
visual-inertial odometry for navigation and estimates reconstruction
poses through two-view initialization and render-based refinement.
Its hierarchical planner combines global traversal with local view
selection to improve coverage while maintaining view overlap for MVS.

On Replica, ActMVS++ outperformed all three baselines in rendering
and mesh quality at both tested levels of odometry drift. On matched
AirSim trajectories, the reconstruction poses reduced absolute
trajectory error and improved rendering quality compared with raw
odometry. Flights in two indoor environments demonstrated closed-loop
operation with onboard odometry and server-side mapping and planning.

\section{Conflict of Interest}
The funding body had no role in the design of the study, collection, analysis, and interpretation of data, writing of the manuscript, or in the decision to publish the results.
No other financial or non-financial conflicts of interest exist. All authors have no competing interests that may affect the impartiality and objectivity of the research outcomes, and all relevant financial disclosures have been fully and transparently reported.

\bibliographystyle{IEEEtran}
\bibliography{ref}

\end{document}